\pdfoutput=1
\PassOptionsToPackage{hyphens}{url}
\documentclass[sigconf,screen,nonacm]{acmart}
\usepackage{amsmath}
\usepackage{algorithmic}
\usepackage{stfloats}
\usepackage{array}
\usepackage{textcomp}
\usepackage{float}
\usepackage{afterpage}
\graphicspath{{figures/}}
\setcopyright{none}
\newcounter{insight}
\newcommand{\designinsight}[1]{%
  \par\vspace{2pt}\noindent\refstepcounter{insight}%
  \colorbox{black!8}{\parbox{\dimexpr\linewidth-2\fboxsep\relax}{%
    \textbf{Design insight I\theinsight:} #1}}%
  \par\vspace{2pt}}
\AtBeginDocument{\brokenpenalty=500\relax}
\begin{document}
\title[From Policies to Systems: Characterizing and Optimizing Embodied AI Execution with EmbodiedPerf]{From Policies to Systems: Characterizing and Optimizing Embodied AI Execution with EmbodiedPerf}

\author{Yichong Zhang}
\authornote{Both authors contributed equally to this work.}
\authornote{Corresponding authors:
  \href{mailto:yichongzhang@gmail.com}{yichongzhang@gmail.com},
  \href{mailto:jiayiqian@gatech.edu}{jiayiqian@gatech.edu}, and
  \href{mailto:zishen.wan@columbia.edu}{zishen.wan@columbia.edu}.}
\affiliation{\institution{Columbia University}\city{New York}\state{NY}\country{USA}}
\author{Jiayi Qian}
\authornotemark[1]
\authornotemark[2]
\affiliation{\institution{Georgia Institute of Technology}\city{Atlanta}\state{GA}\country{USA}}
\author{Yanxiang Zhu}
\affiliation{\institution{Columbia University}\city{New York}\state{NY}\country{USA}}
\author{Zizhuo Wang}
\affiliation{\institution{Columbia University}\city{New York}\state{NY}\country{USA}}
\author{Jason Jabbour}
\affiliation{\institution{Harvard University}\city{Cambridge}\state{MA}\country{USA}}
\author{Zishen Wan}
\authornotemark[2]
\affiliation{\institution{Columbia University}\city{New York}\state{NY}\country{USA}}
\renewcommand{\shortauthors}{Zhang, Qian, et al.}

\begin{abstract}
Embodied AI policies are increasingly capable, but their growing
computational demands strain robots' limited onboard compute and energy
budgets. Improving efficiency requires a systematic understanding of
execution costs and bottlenecks.
Yet existing evaluations (1)~lack comparable measurement, (2)~overlook
co-execution interference between high-level policies and low-level
control, and (3)~often use inference metrics as a proxy for task-level
efficiency. As a result, published efficiency numbers are hard to compare
and hide control delays and task costs. We present EmbodiedPerf, a
benchmark suite and methodology for comparable, interference-aware, and
task-grounded efficiency evaluation. It covers manipulation, whole-body
control, and co-execution across diverse task suites, runtimes, and
server and edge platforms. Its unified contract standardizes inference-
and task-level latency and energy measurements alongside task outcomes.
Characterizing these workloads reveals insights that guide two
applications: a performance model linking operator- and inference-level
costs to task efficiency, and Policy Backbone, a runtime that coordinates
policies on a shared GPU. Given measured call and action counts, the model
captures the effects of four optimizations with task-latency and energy
errors within 11.2\% and 3.1\%.
Relative to uncoordinated co-execution on the same backends, Policy
Backbone reduces control P99 response time by up to $5.8\times$ on Jetson
Thor, $3.0\times$ on H100, and $2.8\times$ on Jetson Orin, and raises a
humanoid controller's landing success in closed-loop simulation from 28
to 47 of 50 trials. Together, EmbodiedPerf and its applications provide a
common basis for measuring, understanding, and improving the efficiency
of embodied AI systems. Project page:
\url{https://wan-research-group.github.io/EmbodiedPerf/}.

\end{abstract}
\maketitle
\begin{figure}[t]
  \centering
  \includegraphics[width=\columnwidth]{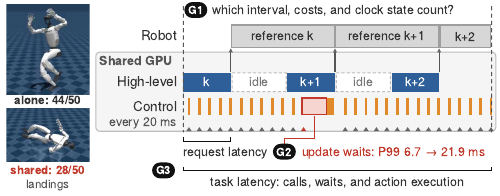}
  \caption{A Unitree G1 robot whose high-level policy (OpenHLM) and controller
  (SONIC) share a Jetson Thor GPU (durations schematic). G1-G3 mark the
  gaps in comparable measurement, co-execution interference, and
  task-level efficiency. Left: SONIC's landing success with standalone and
  shared timing.}
  \label{fig:robot-timeline}
\end{figure}

\begin{figure*}[t]
  \centering
  \includegraphics[width=\textwidth]{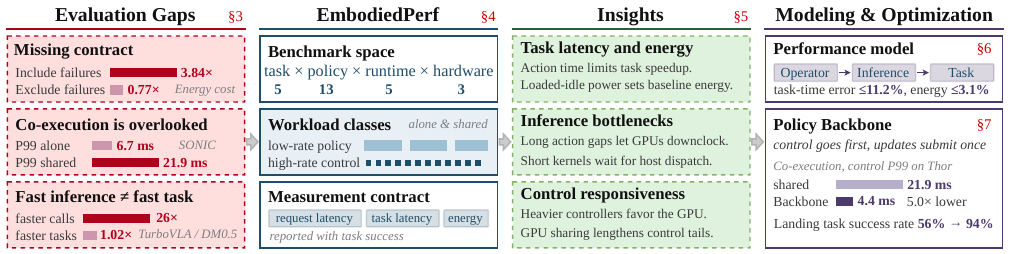}
  \caption{Overview of the paper. Three gaps in embodied efficiency evaluation,
  (1)~comparable measurement, (2)~co-execution interference, and
  (3)~task-level efficiency, motivate EmbodiedPerf. Its measurements yield insights that guide two
  applications.}
  \Description{Four columns connect evaluation gaps, EmbodiedPerf, insights,
  and modeling and optimization. The gaps concern cost accounting, co-execution, and
  inference versus task efficiency. EmbodiedPerf covers the benchmark space,
  workload classes, and measurement contract. Insights concern task latency
  and energy, inference bottlenecks, and control responsiveness. Modeling and
  optimization comprise the performance model and Policy Backbone, with model errors, control
  P99 response time, and landing success.}
  \label{fig:main-overview}
\end{figure*}

\section{Introduction}
\label{sec:introduction}
Learned policies are expanding robots' capabilities, from
language-guided manipulation to humanoid whole-body
control~\cite{physicalintelligence2025pi05,yuan2026fastwam,ben2025homie,luo2025sonic}.
Yet deploying these policies on robots requires meeting growing
computational demands within limited onboard compute and energy
budgets~\cite{zhou2026vlaXpu,nvidiaJetsonThor}. This makes execution
efficiency a central systems concern.

Embodied policies differ from conventional LLM inference workloads
because their execution couples computation with physical action and
environmental feedback~\cite{black2025rtc}. In our synchronous
LIBERO-Spatial setup, for example, the manipulation policy $\pi_{0.5}$
predicts ten actions per call. After executing the first five, the robot
calls the policy with a fresh observation and waits for the next
sequence before acting again. These waits accumulate, so task latency
depends on the number of calls, the latency of each call, and the time
spent executing actions. Whole-body systems add a
controller that issues a short update tens of times per second alongside
the high-level
policy~\cite{kawaharazuka2025vlaReview,hu2026openhlm,wei2026psi0}, every
20\,ms for SONIC~\cite{luo2025sonic}. A delayed control command may no
longer match the robot's current state, potentially destabilizing the
robot or causing task failure. Embodied efficiency therefore concerns
both the time and energy needed to complete a task and the ability to
sustain timely control responses. Figure~\ref{fig:robot-timeline}
illustrates this execution for a Unitree G1 robot.

Existing evaluations provide only a partial view of embodied efficiency.
Embodied benchmarks primarily assess task
success~\cite{liu2023libero,chen2025robotwin2}, while systems studies
typically characterize individual policies or computing
components~\cite{jiang2026vlaPerf,mayoral2023robotperf,wang2026speedupParadox,li2026embodiedEfficiency,jung2026beyondLlmServing,wan2025genaiEmbodied}.
These evaluations leave three gaps
(Section~\ref{sec:efficiency-evaluation-gap},
Table~\ref{tab:related-work-coverage}).

\textbf{(1) Comparable measurement.} Studies use different accounting
boundaries and execution conditions. These choices can reverse policy
rankings. Counting all attempts instead of only
successful episodes changes $\pi_{0.5}$'s GPU energy per success on
RoboTwin from $0.77\times$ to $3.84\times$ that of DM0.5. We need a
contract that fixes what is counted and under which conditions.

\textbf{(2) Co-execution interference.} Prior studies typically evaluate
policies in isolation. Such tests cannot reveal whether high-level
inference delays control updates on a shared GPU. On Jetson Thor, SONIC's P99
response time rises from 6.7\,ms alone to 21.9\,ms with OpenHLM. In
simulation, the robot lands successfully in 44 of 50 trials with
standalone timing and 28 with shared timing. We need to
measure co-execution against matched standalone baselines and to reduce
the interference it reveals.

\textbf{(3) Task-level efficiency.} Evaluations often focus on the
latency of a single policy call. This metric omits the number of calls
per task and the time spent executing actions. On H100, TurboVLA's
calls are $26\times$ as fast as DM0.5's, yet its RoboTwin tasks finish
only 2\% sooner. We need to relate per-call costs to the time and energy
required to complete a task.

To address these gaps, we present \emph{EmbodiedPerf}, a benchmark suite
and methodology for comparable, interference-aware, and task-grounded
efficiency evaluation (Fig.~\ref{fig:main-overview}). It answers the gaps
in order: a common measurement contract fixes what is counted across
task, policy, runtime, and hardware configurations, matched standalone
baselines expose co-execution interference, and inference- and
task-level latency and energy are reported alongside task outcomes.

The measurements show that much of an embodied task's time and energy
lies outside the computation that accelerators speed up
(Section~\ref{sec:standalone-characterization}). In five of eight H100
configurations, action execution takes over 90\% of task time, so even
eliminating inference would speed tasks up by only
$1.02\times$-$1.10\times$. The idle power of a resident policy, accrued
over the whole task, equals 81\%-95\% of gross H100 GPU energy, and at
batch size one, kernel execution accounts for only 13\%-28\% of H100
request latency. From these findings we derive design insights for
embodied accelerators, power management, and runtimes.

These measurements also guide two applications. The execution cost
breakdowns inform an analytical performance model that connects
operator- and inference-level costs to task latency and energy, helping
assess optimization headroom and explain changes in task costs. The
shared-GPU interference guides \emph{Policy Backbone}, a runtime that
prioritizes control updates over high-level inference and submits each
update to the GPU once, without changing the policies' computation.

In summary, this paper makes the following contributions:
\begin{itemize}
\item We present EmbodiedPerf, a benchmark suite and methodology whose
  common measurement contract makes efficiency results comparable across
  configurations. It reports inference- and task-level latency and
  energy alongside task outcomes for manipulation, whole-body control,
  and co-execution on server and edge platforms, and its control sampler
  changes response time by a median of only 1.6\%
  (Sections~\ref{sec:benchmark-methodology}
  and~\ref{sec:benchmark-validation}).
\item We show that much of an embodied task's time and energy lies
  outside accelerated computation, and that GPU sharing inflates the
  control tail far more than its median, with a co-executed controller's
  P99 response time on Thor at 21.9\,ms against a 2.79\,ms median. These
  findings yield design insights for embodied hardware and runtimes
  (Section~\ref{sec:benchmark-results}).
\item We develop an analytical performance model that connects
  operator- and inference-level costs to task latency and energy, to
  bound optimization headroom and explain changes in task costs. Across
  four optimizations on three platforms, its task-latency and
  task-energy errors stay within 11.2\% and 3.1\%
  (Sections~\ref{sec:performance-model}
  and~\ref{sec:performance-model-validation}).
\item We design Policy Backbone, a runtime that coordinates high-level
  policies and low-level controllers on a shared GPU. Relative to
  uncoordinated co-execution on the same backends, it reduces control
  P99 response time by $5.0\times$-$5.8\times$ on Thor,
  $1.4\times$-$3.0\times$ on H100, and $1.5\times$-$2.8\times$ on Orin,
  and raises simulated landing success from 28 to 47 of 50 trials
  (Sections~\ref{sec:co-execution}
  and~\ref{sec:co-execution-optimization}).
\end{itemize}

\section{Background}
\label{sec:background}

\subsection{Embodied Policies}
\label{sec:robotic-task-paradigms}
\label{sec:robotic-interaction-loop}
\label{sec:embodied-policies}
\begin{figure*}[!t]
  \centering
  \includegraphics[width=\textwidth]{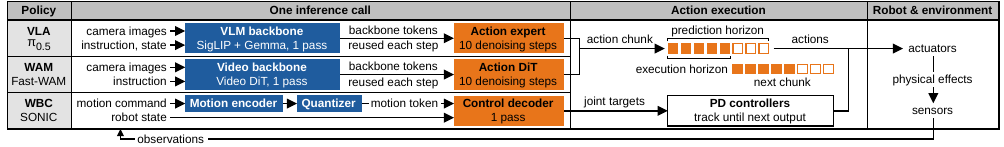}
  \caption{Robotic interaction loop and the inference workflows of three
  policy types: a VLA ($\pi_{0.5}$~\cite{physicalintelligence2025pi05}), a
  WAM (Fast-WAM~\cite{yuan2026fastwam}), and a whole-body control (WBC)
  policy (SONIC~\cite{luo2025sonic}).}
  \label{fig:robotic-interaction-loop}
\end{figure*}

A robot performs a task through repeated interaction with its
environment (Fig.~\ref{fig:robotic-interaction-loop})~\cite{karpas2020automatedPlanning}.
Sensors observe the environment and the robot's own state, such as
camera images and joint measurements. A \emph{policy} maps these
observations and a task goal or command to actions, and the next
observations capture the actions' physical effects. Neural policies
trained from demonstrations or through trial-and-error interaction have
become a mainstream approach in embodied
AI~\cite{ma2024vlaSurvey,gu2025humanoidSurvey}.

\textbf{Manipulation and Task Reasoning.}
Language-guided manipulation requires interpreting an instruction and
determining how to interact with the relevant objects.
Vision-language-action (VLA) models such as $\pi_{0.5}$ generate actions
from camera images and a language
instruction~\cite{physicalintelligence2025pi05}, and world action models
(WAMs) such as Fast-WAM also learn scene dynamics by predicting video
during training~\cite{yuan2026fastwam}. At inference time, both run a
backbone followed by an \emph{action expert}
(Fig.~\ref{fig:robotic-interaction-loop}). The backbone encodes the
observations and instruction once, and the action expert reuses this
encoding across multiple denoising
steps~\cite{black2025pi0,physicalintelligence2025pi05,yuan2026fastwam}.
Each step is a pass through the action expert that refines an
\emph{action chunk}, a short sequence of future
actions~\cite{black2025pi0}. Fast-WAM generates this chunk without
synthesizing future video~\cite{yuan2026fastwam}.

The robot need not execute the entire chunk before obtaining new
feedback. The \emph{prediction horizon} specifies how many actions are
generated, while the \emph{execution horizon} specifies how many are
executed before switching to a new
chunk~\cite{chi2023diffusionPolicy,black2025rtc}. The next policy call can
wait until these actions finish or overlap with their execution, which
affects how recent its observations are when its actions take
effect~\cite{black2025rtc}.

\textbf{Locomotion and Whole-Body Control.}
Whole-body control policies coordinate joint motions to move the robot
and keep it balanced. They combine feedback about the robot's
state~\cite{gu2025humanoidSurvey} with a command, such as HOMIE's walking
commands~\cite{ben2025homie}, or a reference motion, as in
SONIC~\cite{luo2025sonic}. Each call produces one set of joint targets,
which proportional-derivative (PD) controllers at the joints track until
the next output arrives~\cite{ben2025homie,luo2025sonic}.

\subsection{Evaluating Embodied Policies}
\label{sec:policy-evaluation-background}
Embodied benchmarks score policies by task success, usually in
simulation. LIBERO and RoboTwin, for example, evaluate single-arm and
bimanual manipulation, respectively, on tasks that each specify a scene,
a goal, and a success criterion~\cite{liu2023libero,chen2025robotwin2}. An
\emph{episode} is one attempt at a task within a step limit, and the
\emph{success rate} is the fraction of episodes that meet the criterion.
In most simulators, each step advances the modeled world by a specified
interval, which need not match the wall-clock time the step takes to
compute. An episode's wall-clock duration therefore includes simulator
overhead and may not represent the time a physical robot would need.

\subsection{Deployment Platforms}
\label{sec:hardware-support}
Embodied policies can run on external workstations or servers, and many
VLA evaluations use desktop-class GPUs~\cite{zhou2026vlaXpu}. However,
remote inference adds network latency and jitter, and a mobile robot
cannot assume reliable
connectivity~\cite{pohland2026offload,chen2025fogros2plr}. These
constraints motivate onboard inference. Onboard platforms such as NVIDIA
Jetson integrate CPUs and a GPU in one
system-on-chip~\cite{nvidiaJetsonOrin,nvidiaJetsonThor}, and their limited
compute, memory, power, and thermal budgets make execution efficiency
critical~\cite{zhou2026vlaXpu,nvidiaJetsonThorPower}.

\section{Motivation}
\label{sec:motivation}

\subsection{The Importance of Execution Efficiency}
\label{sec:efficiency-motivation}
\textbf{Latency.}
A robot needs both timely control responses and fast task completion.
Delayed control responses can compromise task success because actions
may no longer match the robot's current state~\cite{black2025rtc}. We
illustrate this by replaying two response-time traces measured on Jetson
Thor in a SONIC simulation of a one-leg landing under perturbation. The
robot lands in 44 of 50 trials with standalone timing (P99 6.7\,ms) but
in only 28 with timing measured while sharing the GPU with OpenHLM (P99
21.9\,ms, Fig.~\ref{fig:robot-timeline}). Slow execution also limits how
much work a robot completes. In PhAIL's pick-and-place benchmark, the
best evaluated VLA takes roughly $7\times$ as long to succeed as human
teleoperation of the same robot~\cite{arkhangelskiy2026phail}.

\textbf{Energy.}
On battery-powered robots, policy execution shares a finite energy
supply with sensing and actuation~\cite{zhou2026vlaXpu}, so reducing
computational energy per completed task extends operating time.

\subsection{Three Gaps in Efficiency Evaluation}
\label{sec:efficiency-evaluation-gap}
\begin{figure*}[t]
  \centering
  \includegraphics[width=\textwidth]{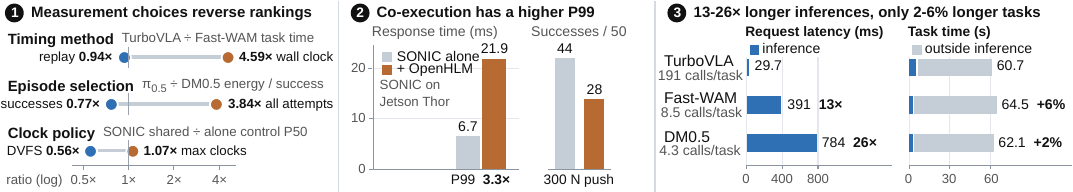}
  \caption{Measured consequences of the three gaps. (1)~The timing method,
  episode selection, and clock policy each reverse a comparison.
  (2)~Sharing the GPU with OpenHLM raises SONIC's P99 response time
  $3.3\times$ on Jetson Thor and lowers landing success from 44 to 28 of 50.
  (3)~TurboVLA's requests are $13\times$-$26\times$ faster, yet its RoboTwin
  tasks finish only 2-6\% sooner on H100.}
  \label{fig:gap-evidence}
\end{figure*}

Section~\ref{sec:introduction} introduced three gaps in how embodied
efficiency is evaluated. This section measures their consequences
(Fig.~\ref{fig:gap-evidence}). Table~\ref{tab:related-work-coverage}
compares EmbodiedPerf's workload and measurement coverage with closely
related studies.
\begin{table}[t]
  \centering
  \caption{Coverage of closely related work. Only EmbodiedPerf covers
  whole-body control (WBC) policies and co-execution.}
  \label{tab:related-work-coverage}
  \footnotesize
  \setlength{\tabcolsep}{2pt}
  \renewcommand{\arraystretch}{0.9}
  \setlength{\aboverulesep}{0.25ex}
  \setlength{\belowrulesep}{0.4ex}
  \begin{tabular*}{\columnwidth}{@{}l@{\extracolsep{\fill}}cccccc@{}}
    \toprule
    \textbf{Dimension} & \cite{jiang2026vlaPerf} & \cite{mayoral2023robotperf} &
    \cite{wang2026speedupParadox} & \cite{li2026embodiedEfficiency} &
    \cite{jung2026beyondLlmServing} & \textbf{Ours} \\
    \midrule
    High-level policy & $\checkmark$ & - & $\checkmark$ & $\checkmark$ & $\checkmark$ & $\checkmark$ \\
    WBC policy & - & - & - & - & - & $\checkmark$ \\
    Co-execution & - & - & - & - & - & $\checkmark$ \\
    Task + cost & - & - & $\checkmark$ & $\checkmark$ & $\checkmark$ & $\checkmark$ \\
    Measured energy & - & - & - & - & $\checkmark$ & $\checkmark$ \\
    Tail latency & - & $\checkmark$ & - & - & $\checkmark$ & $\checkmark$ \\
    Runtime & M & $\checkmark$ & $\checkmark$ & - & $\checkmark$ & $\checkmark$ \\
    Onboard HW & M & $\checkmark$ & $\checkmark$ & - & $\checkmark$ & $\checkmark$ \\
    Physical robot & - & - & $\checkmark$ & - & - & $\checkmark$ \\
    \bottomrule
  \end{tabular*}
  \par\vspace{2pt}
  \begin{minipage}{\columnwidth}
    \footnotesize
    $\checkmark$: covered. -: not covered. M: modeled. Co-execution:
    high-level and WBC policies share compute. Tail: max latency
    in~\cite{mayoral2023robotperf}, mean episode-max RTT
    in~\cite{jung2026beyondLlmServing}, P99 in ours.
  \end{minipage}
\end{table}

\textbf{(1) Efficiency Results Are Not Comparable Without a Common
Contract.}
Comparable measurement requires that studies count the same costs under
the same conditions, because changing either can reverse a comparison
(Fig.~\ref{fig:gap-evidence}, panel~1). Accounting boundaries determine
which costs enter a result. On RoboTwin, TurboVLA takes $4.59\times$ as
long as Fast-WAM in simulation wall-clock time, but about 6\% less under
sim-for-real replay, which paces inference by physical action durations
(Section~\ref{sec:measurement-contract}). Energy comparisons also depend
on whether failed attempts are included. Across ten simulated episodes
per policy on RoboTwin, $\pi_{0.5}$ uses less policy GPU energy than DM0.5
when averaged over successful episodes (5.57 versus 7.27\,kJ), but more
when the energy of all attempts is divided by the number of successes
(27.94 versus 7.27\,kJ).

Execution conditions matter as well. On Thor, full SONIC's
shared-to-standalone median response-time ratio with OpenHLM is 0.56
under default dynamic voltage and frequency scaling (DVFS) but 1.07 with
clocks held at their maximum, so the clock setting alone reverses the
apparent benefit of sharing. A benchmark must fix these choices in a
common measurement contract that specifies the accounting boundaries,
execution conditions, and reported statistics for each configuration
(Section~\ref{sec:measurement-contract}).

\textbf{(2) Co-execution Is a Distinct Workload.}
Embodied systems can combine high-level action generation with low-level
feedback
control~\cite{kawaharazuka2025vlaReview,nvidia2026gr00t17,hu2026openhlm,wei2026psi0,cheng2024navila,xue2025leverb}.
When these policies share hardware, they interfere in ways that
standalone measurements cannot capture. On Jetson Thor, full SONIC's P99
response time rises from 6.7\,ms standalone to 21.9\,ms during
uncoordinated co-execution with OpenHLM (Fig.~\ref{fig:gap-evidence},
panel~2). These are the two traces replayed in
Section~\ref{sec:efficiency-motivation}, where landing success falls from
44 to 28 of 50 trials. A benchmark must characterize co-execution
interference against matched standalone baselines, and a runtime must
reduce the interference that this comparison reveals
(Sections~\ref{sec:workload-taxonomy} and~\ref{sec:co-execution}).

\textbf{(3) Low Request Latency Does Not Imply Low Task Latency.}
Request latency measures the cost of a single policy call. Task latency
also depends on how often the policy is invoked and how long its actions
take to execute, so the two levels can give different pictures of
efficiency~\cite{wang2026speedupParadox,li2026embodiedEfficiency}. On H100
under sim-for-real replay, TurboVLA's calls on RoboTwin are $13\times$
and $26\times$ as fast as those of Fast-WAM and DM0.5, yet its tasks
finish only 6\% and 2\% sooner (Fig.~\ref{fig:gap-evidence}, panel~3).
TurboVLA makes 191 calls per task against 8.5 and 4.3, so its total
inference time per task is actually higher: 5.7\,s versus 3.3 and
3.4\,s. On LIBERO-Spatial on the same platform, Fast-WAM's request
latency is $2.2\times$ that of $\pi_{0.5}$, yet their task latencies are
similar (9.17 versus 9.37\,s, Table~\ref{tab:standalone-matrix}). A
benchmark must measure task-level efficiency alongside per-call cost,
and a model must link the two through call counts and action time
(Sections~\ref{sec:measurement-contract} and~\ref{sec:performance-model}).

\section{EmbodiedPerf Benchmark Methodology}
\label{sec:benchmark-methodology}
\label{sec:implementation}
EmbodiedPerf makes efficiency evaluation comparable, interference-aware,
and task-grounded: a measurement contract fixes what is
counted (Section~\ref{sec:measurement-contract}), matched standalone
baselines expose interference, and task latency and energy are reported
with success.

\subsection{Workload Taxonomy and Suite}
\label{sec:workload-taxonomy}
The embodied workloads we study exhibit two runtime patterns: infrequent,
longer policy calls and frequent, shorter updates with tighter
response-time
requirements~\cite{gu2025humanoidSurvey,kawaharazuka2025vlaReview}. We call
them \emph{low-rate policy inference} and \emph{high-rate feedback
control}, and treat their \emph{co-execution} as a third workload.
\begin{table}[t]
  \centering
  \caption{Workloads and evaluation support in EmbodiedPerf.}
  \label{tab:workload-coverage}
  \footnotesize
  \setlength{\tabcolsep}{3pt}
  \renewcommand{\arraystretch}{1.05}
  \newlength{\labw}\settowidth{\labw}{\itshape Low-rate inference}%
  \begin{tabular}{@{}>{\itshape}p{\labw}
    >{\raggedright\arraybackslash}p{\dimexpr\columnwidth-\labw-2\tabcolsep\relax}@{}}
    \toprule
    \multicolumn{2}{@{}l}{\textbf{Workloads}} \\
    \midrule
    Low-rate inference &
      $\pi_{0.5}$~\cite{physicalintelligence2025pi05}, DM0.5~\cite{dexmal2026opendm},
      Fast-WAM~\cite{yuan2026fastwam}, TurboVLA~\cite{xie2026turbovla},
      $\pi_0$~\cite{black2025pi0}, GR00T~N1.5~\cite{nvidia2025gr00t15},
      RT-1-X~\cite{openx2023rtx} \\
    High-rate control &
      HOMIE balance/walk~\cite{ben2025homie}, SONIC v1.1~\cite{luo2025sonic},
      Metatron v1 prior~\cite{tessler2026metatron} \\
    Co-execution &
      GR00T N1.6~\cite{nvidia2025gr00t16} + HOMIE,
      $\Psi_0$~\cite{wei2026psi0} + SONIC decoder/full,
      GR00T N1.7~\cite{nvidia2026gr00t17} + SONIC decoder,
      OpenHLM $\pi_{0.5}$~\cite{hu2026openhlm} + full SONIC \\
    \midrule
    \multicolumn{2}{@{}l}{\textbf{Evaluation support}} \\
    \midrule
    Benchmarks &
      LIBERO-Spatial~\cite{liu2023libero}, RoboTwin~\cite{chen2025robotwin2},
      RoboCasa~\cite{nasiriany2024robocasa}, SimplerEnv~\cite{li2025simpler},
      real-world evaluation \\
    Runtimes &
      PyTorch (CPU/CUDA, eager, TorchInductor, CUDA graphs), ONNX Runtime,
      JAX/XLA, TensorFlow, TensorRT \\
    Hardware & NVIDIA H100, Jetson AGX Thor, Jetson AGX Orin \\
    \bottomrule
  \end{tabular}
\end{table}

\textbf{Low-Rate Policy Inference.}
Low-rate policies compute in bursts that alternate or overlap with action
execution. Most manipulation policies in our suite, including VLA and WAM
models, follow this pattern, as does motion-reference generation such as
OpenHLM~\cite{physicalintelligence2025pi05,yuan2026fastwam,hu2026openhlm}.
EmbodiedPerf records the cost and timing of each call alongside episode
latency and energy.

\textbf{High-Rate Feedback Control.}
High-rate controllers receive periodic requests that must be served
promptly throughout execution. Whole-body controllers in our suite follow
this pattern, and our SONIC configuration issues a request every
20\,ms~\cite{luo2025sonic}. EmbodiedPerf records the response time of every
update, including the tail of its distribution.

\textbf{Co-execution.}
Co-execution places low-rate inference and high-rate control on one
computing platform, so longer inference calls overlap with periodic
control requests (Fig.~\ref{fig:robot-timeline}). Whole-body systems do
this when a motion generator supplies references that a feedback
controller tracks~\cite{nvidia2026gr00t17,hu2026openhlm,wei2026psi0}.
EmbodiedPerf compares both policies' timelines against matched standalone
baselines with the same inputs and settings, so that the difference
isolates the effect of sharing.

\textbf{Workload Suite.}
We select workloads by four criteria. The policies are publicly
available, together they cover both runtime classes and their
co-execution, their tasks come from standard suites, and they span
distinct execution patterns, from multi-step denoising action experts to
single-pass controllers taking 0.14\,ms (HOMIE, CPU) to 7.0\,ms (Metatron,
Thor GPU, Table~\ref{tab:control-placement}) per update.
Table~\ref{tab:workload-coverage} lists the workloads with the supported
benchmarks, inference runtimes, and hardware platforms. Runtime and
hardware support varies by workload, and
Section~\ref{sec:benchmark-setup} details the evaluated configurations.

\subsection{Benchmark Design}
\label{sec:benchmark-design}
\begin{figure}[!htbp]
  \centering
  \includegraphics[width=\linewidth]{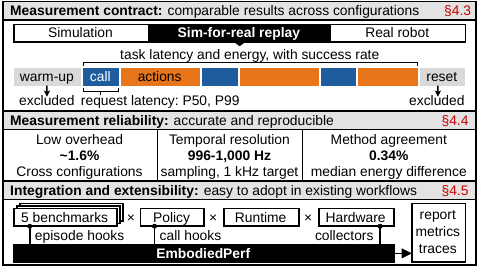}
  \caption{EmbodiedPerf design. The measurement contract makes results
  comparable (Section~\ref{sec:measurement-contract}), measurement
  reliability keeps them accurate (Section~\ref{sec:measurement-reliability}),
  and hooks and collectors integrate with existing workflows
  (Section~\ref{sec:integration-extensibility}).}
  \label{fig:benchmark-design}
\end{figure}

EmbodiedPerf treats a fully specified task-policy-runtime-hardware
configuration as the evaluation unit, because measured latency and energy
depend on all four. A comparison varies one factor and holds the others
fixed. Fig.~\ref{fig:benchmark-design} summarizes the three components
built around this unit: the measurement contract
(Section~\ref{sec:measurement-contract}), measurement reliability
(Section~\ref{sec:measurement-reliability}), and workflow integration
(Section~\ref{sec:integration-extensibility}).

\subsection{Measurement Contract}
\label{sec:measurement-contract}
The measurement contract defines which costs and outcomes enter a result,
the conditions under which they are measured, and how measurements are
aggregated (Section~\ref{sec:efficiency-evaluation-gap}).

\textbf{Execution Modes.}
EmbodiedPerf offers three execution modes for different evaluation
objectives (Section~\ref{sec:policy-evaluation-background}).
\emph{Simulation-based execution} measures the wall-clock time and energy
of the policy-simulator loop, the cost of simulated evaluation and
reinforcement-learning rollouts~\cite{li2025simpler,luo2025sonic}.
\emph{Sim-for-real replay} pairs standard benchmark tasks with timing that
approximates physical execution, and is our primary basis for task-level
latency and energy. It replays observations recorded in simulation
through the policy on the target hardware and paces calls by physical
action durations and the control period, counting inference and the waits
for action execution but not simulation or rendering. \emph{Real-robot
execution} runs the policy in the robot's physical feedback loop, where
delays can change later observations, and measures task latency, energy,
and success.

\textbf{Timing and Energy Boundaries.}
EmbodiedPerf reports one latency metric for each unit of work. Request
latency covers a policy call from dispatch to output availability (its
service time). Response time covers a periodic control update from its
scheduled release to output availability, adding any wait before
dispatch. Task latency covers active execution until success, failure, or
timeout, including inference, action execution, and waits but not
initialization, warmup, or reset. Energy is measured over the
corresponding interval from hardware counters or integrated power,
including idle consumption, within a reported scope such as the GPU or
the board.

\textbf{Aggregation and Reporting.}
Latency and energy are always reported with task success. Because failed
episodes stop early or at a configured limit, task latency and energy are
averaged over successful episodes, while success rates cover all
episodes. These averages describe successful execution and exclude the
cost of failed retries. For sim-for-real replay, costs come from
replaying successful simulation episodes and success rates from the
original simulation evaluation. Request latency and response time are
summarized by P50 and P99 over completed requests after warmup, and
periodic workloads also report scheduled, completed, and skipped
releases. Results are summarized separately for each execution mode, and
each summary lists the numbers of tasks, episodes, requests, and repeated
runs.

\textbf{Execution Conditions.}
Each result is tied to a declared task-policy-runtime-hardware
configuration. The tasks and episodes, the replayed observations, the
policy weights, the action durations, and the control period are fixed,
while the runtime and compilation mode, CPU or GPU placement, clock and
power settings, and co-execution scheduling may vary and must be
declared. An optimization that changes a policy's inference
configuration, such as its denoising steps or executed horizon, is
reported with its own success rate, so that lost success cannot pass as
an efficiency gain (Table~\ref{tab:model-validation}).

\subsection{Measurement Reliability}
\label{sec:measurement-reliability}
\label{sec:robustness-targets}
Measurements must not materially alter the execution they capture.
EmbodiedPerf targets three properties, validated in
Section~\ref{sec:benchmark-validation}. \emph{Low overhead}:
instrumentation and sampling add little latency or resource demand, which
matters most for short, frequent control updates. \emph{Sufficient
temporal resolution}: per-request timing resolves short control
responses, and resource sampling sustains its configured rate.
\emph{Agreement across methods}: energy from integrated sampled power and
from hardware-counter differences matches over the same interval and
scope.

\subsection{Integration and Extensibility}
\label{sec:integration-extensibility}
EmbodiedPerf fits existing evaluation workflows and extends to new
workloads and platforms. Benchmark developers connect a new evaluation
loop through hooks for episode boundaries, task outcomes, and policy and
environment calls. Policy developers adapt a policy to a supported
evaluator's interface, with optional hooks that time inference stages.
System evaluators enable profiling by configuration, and each run reports
metrics and traces with task outcomes. Separate resource collectors let
hardware support grow independently of policy integration.
\par

\section{Benchmarking Results and Insights}
\label{sec:benchmark-results}

\subsection{Experimental Setup}
\label{sec:benchmark-setup}
\textbf{Implementation.}
EmbodiedPerf records policy-call and episode boundaries with lightweight
markers. Resource sampling runs in a separate Python process targeting
20\,Hz for low-rate inference and uses a native C sampler targeting
1\,kHz for high-rate control. The C sampler uses preallocated buffers and
a separate writer thread to limit measurement overhead.

\textbf{Evaluated Configurations.}
Section~\ref{sec:standalone-characterization} studies $\pi_{0.5}$,
DM0.5, Fast-WAM, and TurboVLA on LIBERO-Spatial and RoboTwin on H100,
$\pi_{0.5}$, DM0.5, and Fast-WAM on Thor, $\pi_{0.5}$ and Fast-WAM on Orin,
and HOMIE, full SONIC, and Metatron on Thor and Orin.
Section~\ref{sec:shared-platform-characterization} studies three
co-execution pairs on each platform.

\textbf{Platforms.}
We use NVIDIA H100 80GB for server measurements and Jetson AGX Thor and
Jetson AGX Orin for edge measurements. Energy covers the GPU on H100,
the board input on Thor, and the module on Orin.

\textbf{Execution Protocol.}
Experiments follow the measurement contract in
Section~\ref{sec:measurement-contract}. For the policy-task matrix,
simulation-based evaluation places the policy and simulator on separate
GPUs to avoid GPU contention between them. Replay runs only the policy
on the target GPU. Control and co-execution use periodic replay with
control requests issued at 50\,Hz. Each policy executes requests
sequentially, and a delayed request executes only if it is less than one
period late; otherwise it is skipped. We report completed-request
quantiles and skipped releases separately. Each control condition on Thor
and Orin schedules 5{,}000 releases, so its P99 rests on about 50 tail
samples when all complete.

\begin{table*}[!t]
  \centering
  \caption{High-level policies measured with EmbodiedPerf, using PyTorch eager
  replay, success rates from simulation, and default
  DVFS on edge platforms (energy scopes in Section~\ref{sec:benchmark-setup}).
  Bold marks action shares above 90\%.}
  \label{tab:main-results}
  \label{tab:standalone-matrix}
  \footnotesize
  \newcommand{\arowsep}{1.95pt}%
  \setlength{\tabcolsep}{1.8pt}
  \renewcommand{\arraystretch}{0.95}
  \setlength{\aboverulesep}{0.25ex}
  \setlength{\belowrulesep}{0.4ex}
  \begin{tabular}[t]{@{}c@{}}
    \textbf{(a) H100: action execution dominates task time (F1, F2)}\\[1pt]
    \begin{tabular}{@{}lrrrrrrr@{\hspace{6pt}}rrrrrrr@{}}
      \toprule
      & \multicolumn{7}{c}{\textbf{LIBERO-Spatial}} &
      \multicolumn{7}{c}{\textbf{RoboTwin}} \\
      \cmidrule(lr){2-8}\cmidrule(l){9-15}
      & Succ. & Request & Calls & Task & Infer. & Action & Energy
      & Succ. & Request & Calls & Task & Infer. & Action & Energy \\
      \textbf{Policy} & (\%) & (ms) & /task & (s) & (\%) & (\%) & (kJ)
      & (\%) & (ms) & /task & (s) & (\%) & (\%) & (kJ) \\
      \midrule
      $\pi_{0.5}$ & 98 & 171.3 & 21.8 & 9.37 & 39.9 & 57.1 & 1.35
      & 58 & 208.2 & 4.2 & 38.01 & 2.3 & \textbf{97.5} & 4.64 \\[\arowsep]
      DM0.5 & 99 & 672.4 & 10.5 & 12.17 & 58.0 & 41.5 & 1.62
      & 95 & 784.3 & 4.3 & 62.13 & 5.4 & \textbf{94.4} & 7.60 \\[\arowsep]
      Fast-WAM & 97 & 381.4 & 10.7 & 9.17 & 44.5 & 54.9 & 1.25
      & 99 & 391.0 & 8.5 & 64.47 & 5.2 & \textbf{94.7} & 7.91 \\[\arowsep]
      TurboVLA & 97 & 25.3 & 8.7 & 5.29 & 4.2 & \textbf{94.8} & 0.64
      & 88 & 29.7 & 191.0 & 60.74 & 9.3 & \textbf{90.3} & 7.47 \\[\arowsep]
      \bottomrule
    \end{tabular}
  \end{tabular}\hfill
  \begin{tabular}[t]{@{}c@{}}
    \textbf{(b) LIBERO-Spatial on edge platforms (F2)}\\[1pt]
    \begin{tabular}{@{}l@{\hspace{5pt}}lrrr@{}}
      \toprule
      & & Request & Task & Energy \\
      \textbf{Policy} & \textbf{Platform} & (ms) & (s) & (kJ) \\
      \midrule
      $\pi_{0.5}$ & H100 & 171.3 & 9.37 & 1.35 \\
       & Thor & 376.0 & 13.47 & 0.517 \\
       & Orin & 1562.4 & 40.59 & 0.535 \\
      \midrule
      Fast-WAM & H100 & 381.4 & 9.17 & 1.25 \\
       & Thor & 543.6 & 10.58 & 0.389 \\
       & Orin & 2360.4 & 30.10 & 0.376 \\
      \bottomrule
    \end{tabular}
  \end{tabular}
\end{table*}

\subsection{Measurement Validation}
\label{sec:benchmark-validation}
We validate the three measurement properties in
Section~\ref{sec:measurement-reliability} using H100 profiling
sessions spanning 13 policies and four task suites, and Thor control
sessions spanning four controllers, five ONNX Runtime configurations,
and three repetitions.

\textbf{Low Measurement Overhead.}
Paired runs with sampling enabled and disabled measure its effect on
policy latency. In control
sessions, the sampler occupies 4.0\%-4.9\% of one CPU core, on a
core separate from the policy, and a sample costs 8-19\,$\mu$s at P99.
Running the control policies with and without the sampler changes their response time by a median of 1.6\%, and for a 0.08 ms controller the
change is within run-to-run variation. For high-level policies, the
profiler adds up to 2.2 ms of timing overhead.

\textbf{Sufficient Temporal Resolution.}
We timestamp each request directly to measure latency, while periodic sampling records power and resource utilization. Across the control
sessions, the sampler sustains 996-1{,}000\,Hz against its 1\,kHz target
and drops no records. For low-rate policy inference, resource sampling reaches a median of
19.94\,Hz against a 20\,Hz target.

\textbf{Agreement Across Measurement Methods.}
We compare GPU energy from integrated power and counter differences
over the same episode interval. Averaged within each session, their
absolute difference relative to the counter has a median of 0.34\% and a
maximum of 4.3\%, and across the replayed tasks of
Section~\ref{sec:standalone-characterization} a median of 0.14\% and a
maximum of 2.1\%.

\subsection{Standalone Workload Characterization}
\label{sec:standalone-characterization}
\begin{figure*}[t]
  \centering
  \includegraphics[width=\textwidth]{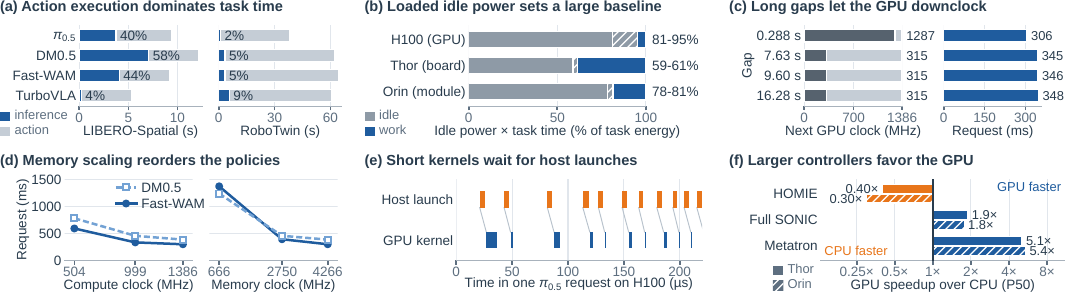}
  \caption{Measurements behind findings F1-F6
  (Section~\ref{sec:standalone-characterization}), one panel per finding
  (values in Tables~\ref{tab:main-results}-\ref{tab:control-placement}).
  Blue is GPU work, orange host work, and gray time or energy outside GPU
  work. Hatching in (b) is the range across configurations.}
  \label{fig:standalone-findings}
\end{figure*}

We analyze standalone policies to understand how their execution
patterns interact with hardware to determine latency and energy.
Combining the task- and request-level results in
Tables~\ref{tab:main-results} and~\ref{tab:control-placement} with the
hardware measurements in Table~\ref{tab:standalone-measurements}, we derive insights for
architecture and runtime design. Fig.~\ref{fig:standalone-findings}
shows the measurement behind each one.

\textbf{F1: Action Execution Limits the Benefit of Faster Inference.}
In five of the eight H100 replay configurations, action execution
accounts for over 90\% of task time (Fig.~\ref{fig:standalone-findings}a). With
that action time unchanged, even eliminating inference entirely would
yield only a $1.02\times$-$1.10\times$ task speedup, compared with
$1.7\times$-$2.4\times$ in the other three. This speedup potential
depends on the total inference time accumulated over a task, which is
determined by both request latency and call count
(Table~\ref{tab:main-results}a).
\designinsight{Embodied runtimes should coordinate inference and action
execution to reduce task latency.}

\textbf{F2: Loaded Idle Power Sets a Large Energy Baseline.}
The estimated loaded-idle baseline is a large fraction of gross task
energy across the three platforms (Fig.~\ref{fig:standalone-findings}b). We estimate this baseline by multiplying
loaded idle power (measured with the policy resident but not executing)
by the full task duration. It is equivalent to 81\%-95\% of gross GPU
energy on H100
(Tables~\ref{tab:main-results}a and~\ref{tab:standalone-measurements}a). For $\pi_{0.5}$ and Fast-WAM on Thor's
LIBERO-Spatial replay, the corresponding baseline is 59\%-61\% of
board energy, compared with 78\%-81\% of module energy on Orin
(Tables~\ref{tab:main-results}b and~\ref{tab:standalone-measurements}a).
\designinsight{Embodied platforms should minimize the baseline power
required to keep policies resident throughout task execution.}

\textbf{F3: Alternating Inference and Action Execution Requires
Fast Power-State Transitions.}
On Thor under default DVFS, longer gaps between identical $\pi_{0.5}$
requests allow the GPU to downclock, increasing latency from 306\,ms
with 0.288\,s gaps to 345-348\,ms with 7.63-16.28\,s gaps
(Fig.~\ref{fig:standalone-findings}c, Table~\ref{tab:standalone-measurements}b).
Long action intervals create opportunities for low-power
operation, but starting the next inference burst at a reduced clock
incurs a latency penalty.
\designinsight{Embodied hardware should coordinate fast power-state
transitions with the action schedule, preparing for requests before
utilization rises.}

\begin{table*}[!t]
  \centering
  \caption{Hardware and runtime measurements behind findings F2-F5. (b) and (d) are measured on Thor.}
  \label{tab:standalone-measurements}
  \footnotesize
  \setlength{\tabcolsep}{1.8pt}
  \renewcommand{\arraystretch}{0.95}
  \setlength{\aboverulesep}{0.25ex}
  \setlength{\belowrulesep}{0.4ex}
  \begin{minipage}[t]{0.322\textwidth}
    \centering
    \textbf{(a) A resident policy draws large idle power (W, F2)}\\[1pt]
    \begin{tabular*}{\linewidth}{@{\extracolsep{\fill}}lrrrrr@{}}
      \toprule
      & No model & $\pi_{0.5}$ & DM0.5 & Fast-WAM & TurboVLA \\
      \midrule
      H100 & 71.7 & 116.5 & 111.4 & 113.1 & 110.0 \\
      Thor & 14.9 & 22.6 & - & 22.6 & - \\
      Orin & 4.1 & 10.7 & - & 9.8 & - \\
      \bottomrule
    \end{tabular*}\par\vspace{4pt}
    \textbf{(b) Long gaps let the GPU downclock (F3)}\\[1pt]
    \begin{tabular*}{\linewidth}{@{\extracolsep{\fill}}lrrcr@{}}
      \toprule
      \textbf{Intervals} & Actions & Interval & GPU clock (MHz) & Request \\
      \textbf{of} & /call & (s) & return $\to$ next & (ms) \\
      \midrule
      $\pi_{0.5}$ & 32 & 9.60 & 1386 $\to$ \phantom{0}315 & 346 \\
      DM0.5 & 50 & 16.28 & 1386 $\to$ \phantom{0}315 & 348 \\
      Fast-WAM & 24 & 7.63 & 1386 $\to$ \phantom{0}315 & 345 \\
      TurboVLA & 1 & 0.288 & 1386 $\to$ 1287 & 306 \\
      \bottomrule
    \end{tabular*}
  \end{minipage}\hfill
  \begin{minipage}[t]{0.664\textwidth}
    \begin{tabular}[t]{@{}c@{}}
      \textbf{(c) Faster runtimes on H100 (F5)}\\[1pt]
      \begin{tabular}{@{}llrrrrr@{}}
        \toprule
        & & \multicolumn{2}{c}{\textbf{Request}} &
        \multicolumn{2}{c}{\textbf{Task}} & \textbf{Energy} \\
        \cmidrule(lr){3-4}\cmidrule(lr){5-6}
        \textbf{Policy} & \textbf{Runtime} & (ms) & ($\times$) & (s) &
        ($\times$) & (kJ) \\
        \midrule
        $\pi_{0.5}$ & PyTorch eager & 171.3 & & 9.37 & & 1.35 \\
        & JAX/XLA & 53.0 & 3.23 & 6.42 & 1.46 & 1.000 \\
        & Inductor & 38.4 & 4.46 & 6.10 & 1.54 & 0.908 \\
        \midrule
        Fast-WAM & PyTorch eager & 381.4 & & 9.17 & & 1.25 \\
        & CUDA graph & 107.6 & 3.54 & 6.20 & 1.48 & 0.879 \\
        & Inductor & 140.9 & 2.71 & 6.55 & 1.40 & 0.901 \\
        \bottomrule
      \end{tabular}
    \end{tabular}\hfill
    \begin{tabular}[t]{@{}c@{}}
      \textbf{(d) Memory clock reorders policies (F4)}\\[1pt]
      \begin{tabular}{@{}rrrrr@{\hspace{6pt}}rrr@{}}
        \toprule
        \multicolumn{2}{c}{\textbf{Clock} (MHz)} &
        \multicolumn{3}{c}{\textbf{DM0.5}} &
        \multicolumn{3}{c}{\textbf{Fast-WAM}} \\
        \cmidrule(r){1-2}\cmidrule(lr){3-5}\cmidrule(l){6-8}
        Comp. & Mem. & (ms) & (s) & (kJ) & (ms) & (s) & (kJ) \\
        \midrule
        1386 & 4266 & 383.9 & 9.23 & 0.352 & 298.2 & 8.72 & 0.323 \\
        999 & 4266 & 454.2 & 9.98 & 0.348 & 332.8 & 9.10 & 0.312 \\
        504 & 4266 & 777.7 & 13.43 & 0.406 & 590.0 & 11.98 & 0.366 \\
        1386 & 2750 & 454.8 & 9.99 & 0.371 & 391.0 & 9.75 & 0.352 \\
        1386 & 665.6 & 1234.6 & 18.31 & 0.564 & 1367.9 & 20.68 & 0.615 \\
        \bottomrule
      \end{tabular}
    \end{tabular}\par\vspace{2pt}
    Energy scopes follow Section~\ref{sec:benchmark-setup}. -: unmeasured.
    (a) Mean power between LIBERO-Spatial replay requests.
    (b) $\pi_{0.5}$ inference under default DVFS with request schedules
    drawn from each policy's RoboTwin rollouts.
    (c) LIBERO-Spatial, with $\times$ the speedup over PyTorch eager.\looseness=-1
  \end{minipage}
\end{table*}

\textbf{F4: Policies Benefit Differently from Compute and Memory
Scaling.}
On Thor, DM0.5 and Fast-WAM show similar request-latency sensitivity to
GPU clock changes, but Fast-WAM is more sensitive to memory bandwidth.
Sweeping the two clocks independently under sim-for-real replay shows
that reducing memory frequency can reverse their rankings in both
request latency and task time (Fig.~\ref{fig:standalone-findings}d,
Table~\ref{tab:standalone-measurements}d).
Lower memory clocks also increase task energy, as longer execution
outweighs lower average power.
\designinsight{Embodied hardware and policy selection should be
co-designed, as policies differ in their sensitivity to compute
throughput and memory bandwidth.}

\textbf{F5: Kernel Dispatch Limits Inference at Batch Size One.}
On H100, host submission is a primary bottleneck for batch-one inference,
typical of closed-loop deployment on a single robot. Short kernels and
host launch gaps leave the GPU underutilized
(Fig.~\ref{fig:standalone-findings}e). Kernel
execution accounts for only 13\%-28\% of unprofiled request latency
across eight diagnostic configurations. CUDA graph
replay~\cite{nvidiaCudaGraphs} preserves Fast-WAM's kernels and outputs
but reduces request latency by $3.5\times$
(Table~\ref{tab:standalone-measurements}c), exceeding the gain possible
from accelerating kernel execution alone.
\designinsight{Hardware and runtime design for batch-one embodied
inference should prioritize reducing host-side submission and
kernel-launch overhead.}

\afterpage{\afterpage{\begin{table}[t]
  \centering
  \caption{Larger controllers favor the GPU (F6): placement with
  clocks held at maximum. Bold marks the faster P50.}
  \label{tab:control-placement}
  \footnotesize
  \setlength{\tabcolsep}{2.2pt}
  \renewcommand{\arraystretch}{0.95}
  \setlength{\aboverulesep}{0.25ex}
  \setlength{\belowrulesep}{0.4ex}
  \begin{tabular*}{\columnwidth}{@{}l@{\hspace{4pt}}l@{\extracolsep{\fill}}rrrrrr@{}}
    \toprule
    & & \multicolumn{3}{c}{\textbf{CPU}} &
    \multicolumn{3}{c}{\textbf{GPU}} \\
    \cmidrule(lr){3-5}\cmidrule(l){6-8}
    & & P50 & P99 & Energy & P50 & P99 & Energy \\
    & \textbf{Policy} & (ms) & (ms) & (J/upd.) & (ms) & (ms) & (J/upd.) \\
    \midrule
    Thor & HOMIE & \textbf{0.144} & 0.300 & 0.494 & 0.361 & 0.620 & 0.500 \\
    & Full SONIC & 3.005 & 4.355 & 0.543 & \textbf{1.592} & 2.082 & 0.540 \\
    & Metatron & 35.229 & 45.048 & 1.049 & \textbf{6.968} & 7.808 & 0.703 \\
    \midrule
    Orin & HOMIE & \textbf{0.259} & 0.317 & 0.132 & 0.869 & 0.925 & 0.132 \\
    & Full SONIC & 6.372 & 7.054 & 0.184 & \textbf{3.612} & 3.680 & 0.170 \\
    & Metatron & 208.078 & 221.711 & 1.922 & \textbf{38.654} & 48.423 & 0.338 \\
    \bottomrule
  \end{tabular*}
  \par\vspace{2pt}
  \begin{minipage}{\columnwidth}\raggedright
  CPU runs use eight threads, and both use ONNX Runtime. Each condition
  releases 5{,}000 updates at 50\,Hz in one 100\,s window, and P50 and P99
  cover completed updates. Energy (J/upd.) is the gross energy of the whole
  window, including the idle time between updates and after skipped
  releases, divided by the number of completed updates. It covers the
  board input on Thor and the module on Orin.
  \end{minipage}
\end{table}
}}
\textbf{F6: Control Policy Placement Depends on Computational
Demand.}
GPU placement becomes more attractive as control policies grow in
computational demand. On Thor and Orin with clocks held at the maximum
of their power modes, HOMIE
responds faster on the CPU, whereas full SONIC and Metatron benefit from
GPU execution (Fig.~\ref{fig:standalone-findings}f,
Table~\ref{tab:control-placement}). This progression is consistent with offload
overhead becoming less significant as controller computation grows.
Faster GPU execution, however, does not guarantee the required control
rate. On Orin, Metatron completes only 3{,}490 of 5{,}000 updates scheduled
at 50\,Hz, versus 505 on the CPU, with a GPU P99 of 48.4\,ms.
\designinsight{As control policies scale up, embodied accelerators
should provide predictable latency for frequent control updates
alongside longer inference bursts.}

These standalone findings reveal a complex design space in which
multiple interacting factors shape task latency and energy. Reasoning
systematically about this space requires understanding each factor's
contribution and how these factors combine to determine task cost.
We therefore develop an analytical performance model that connects
operator, call, and task costs to identify dominant factors and quantify
optimization headroom (Section~\ref{sec:performance-model}).

\subsection{Co-execution on Shared Computing Platforms}
\label{sec:shared-platform-characterization}
The Original columns of Table~\ref{tab:coexecution-results}a report
uncoordinated co-execution of three policy pairs on H100, Thor, and Orin,
with each policy running in a separate process on one GPU.

\textbf{F7: Sharing a GPU Lengthens the Control Tail.}
Co-execution places frequent control updates alongside longer bursts of
high-level inference. Updates that encounter competing GPU work can
incur additional waiting, producing delays that the median response time
can hide. On Thor, uncoordinated co-execution of full SONIC with OpenHLM has a
control P99 of 21.9\,ms despite a median of 2.79\,ms
(Table~\ref{tab:coexecution-results}a). This gap shows why the median response time
alone is insufficient to characterize control responsiveness under GPU
sharing.

\designinsight{Shared accelerators should provide latency isolation for
periodic control alongside high-level inference.}
On existing GPUs, we pursue this goal by coordinating policy submissions
through Policy Backbone (Section~\ref{sec:co-execution}).

\subsection{Real-Robot Evaluation}
\label{sec:real-robot-evaluation}
\begin{figure}[t]
  \centering
  \begin{minipage}[t]{0.49\linewidth}
    \centering
    \includegraphics[width=\linewidth]{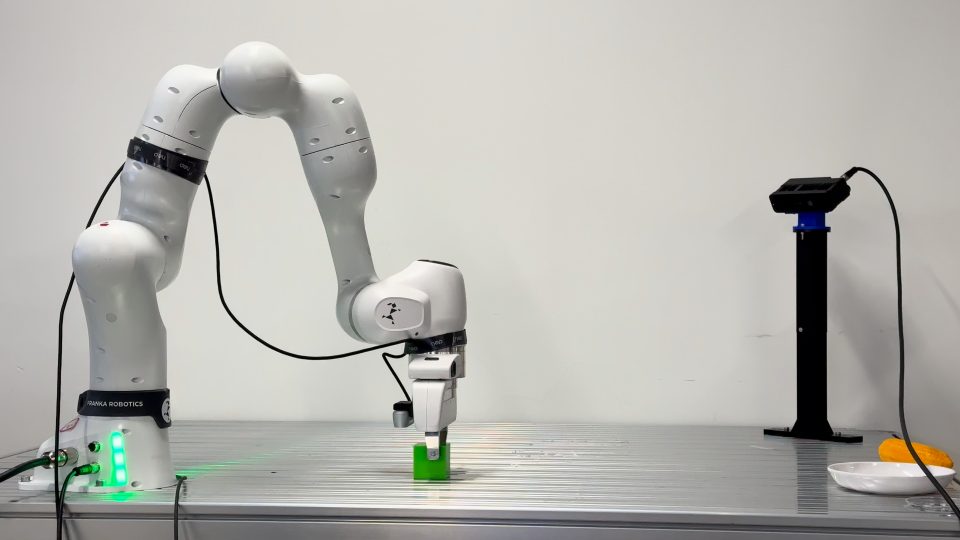}\\[-1pt]
    {\small (a) Before lifting}
  \end{minipage}\hfill
  \begin{minipage}[t]{0.49\linewidth}
    \centering
    \includegraphics[width=\linewidth]{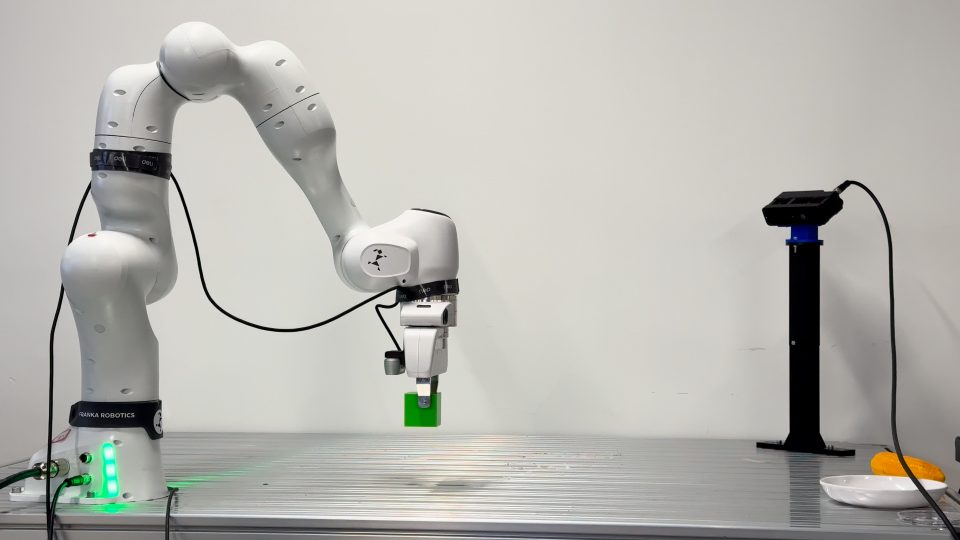}\\[-1pt]
    {\small (b) After lifting}
  \end{minipage}
  \caption{Real-robot deployment: EmbodiedPerf measures $\pi_{0.5}$ on an
  RTX~5090 host while a Franka arm executes ``pick up the green cube''
  (Section~\ref{sec:real-robot-evaluation}).}
  \label{fig:real-robot-evaluation}
  \Description{Two experiment photographs show the Franka gripper holding
  the green cube at the tabletop before lifting and above the tabletop
  after lifting.}
\end{figure}

We also deploy EmbodiedPerf alongside $\pi_{0.5}$ on an RTX 5090 host
connected to a Franka arm for the task ``pick up the green cube''
(Fig.~\ref{fig:real-robot-evaluation}). EmbodiedPerf records a P50
request latency of 63.69\,ms, an inference update
rate of 1.821\,Hz, and an action command rate of 14.59\,Hz.
For a target displacement of 10\,cm, the robot moves 9.86\,cm in 3.187\,s.
These measurements demonstrate that EmbodiedPerf supports efficiency
evaluation in real-robot settings.

\subsection{Robot-Use Agent Evaluation}
\label{sec:robot-use-agent-evaluation}
Table~\ref{tab:rua-replay} summarizes our replay measurements for two
robot-use agents (RUAs).
On LIBERO-Spatial, \href{https://github.com/mit-han-lab/pear}{PEAR} ran its
27B model locally on Jetson AGX Thor. On RoboDojo's toy-car pickup task,
\href{https://github.com/Open-RUA/uni-robot-agent}{uni-robot-agent} called
GPT-6 Astra through a cloud API. Each run replayed one successful recorded
trajectory and issued fresh model requests at the recorded decision points.

\begin{table}[!htbp]
  \centering
  \caption{Robot-use agent replay. Request latencies are per-call percentiles.
    Energy is measured at the Thor board input and covers only the client
    for cloud inference.}
  \label{tab:rua-replay}
  \footnotesize
  \setlength{\tabcolsep}{2pt}
  \begin{tabular*}{\columnwidth}{@{\extracolsep{\fill}}lrrrrr@{}}
    \toprule
    & & \multicolumn{2}{c}{Request (s)} & Replay & Energy \\
    \cmidrule(lr){3-4}
    Agent & Calls & P50 & P99 & (s) & (kJ) \\
    \midrule
    PEAR            & 10 & 92.96 & 312.79 & 1{,}324.45 & 97.043 \\
    uni-robot-agent &  7 &  5.17 &  10.29 &      40.17 &  0.819 \\
    \bottomrule
  \end{tabular*}
\end{table}

For a reasoning-based RUA, both inference time and action duration can vary
from step to step. Depending on the task and what it observes, the agent may
generate more or fewer reasoning tokens, choose a different tool, or revise
its plan.

\section{Performance Model}
\label{sec:performance-model}

\begin{figure}[t]
  \centering
  \includegraphics[width=\linewidth]{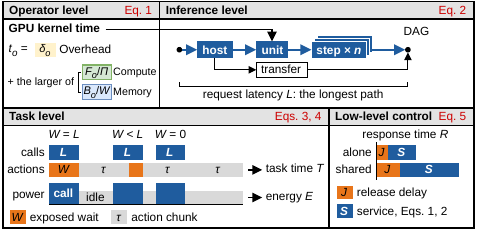}
  \caption{Hierarchical performance model. Kernel costs
  (Eq.~\ref{eq:model-operator}) compose into request latency $L$
  (Eq.~\ref{eq:model-inference}). Calls, waits $W$, and action chunks
  $\tau$ set task time (Eq.~\ref{eq:model-task}) and energy
  (Eq.~\ref{eq:model-energy}). Release delay $J$ plus service time $S$
  gives control response time $R$ (Eq.~\ref{eq:model-control}).}
  \label{fig:performance-model-overview}
\end{figure}

The performance model composes operator, inference, and task costs
(Fig.~\ref{fig:performance-model-overview}) to quantify how much each
optimization target of insights I1, I2, and I5, namely exposed inference
waits, loaded-idle energy, and host-side dispatch, can improve a task.
Because these costs interact (F1-F5), an isolated measurement of a local
change does not reveal its task-level effect. The model has two uses. It
bounds headroom by removing a targeted cost from measurements collected
under EmbodiedPerf's contract (Section~\ref{sec:measurement-contract})
and recomputing task cost, and it explains an optimization's outcome by propagating measured changes
into task latency and energy.

\begin{figure*}[!t]
  \centering
  \includegraphics[width=\textwidth]{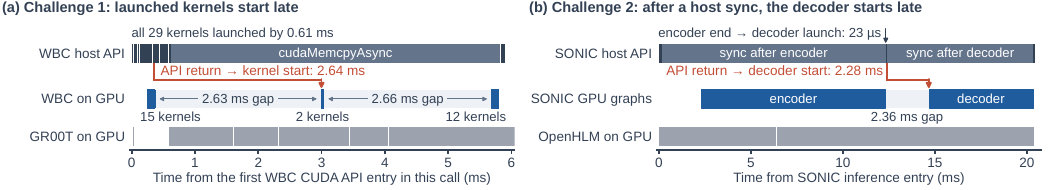}
  \caption{Two sources of control delay when policies share Thor's GPU.
  (a)~A control kernel sharing the GPU with GR00T starts 2.64\,ms after its
  launch API returns. (b)~A SONIC decoder sharing the GPU with OpenHLM is
  launched only after a host synchronization and starts 2.28\,ms after its
  launch API returns.}
  \label{fig:coexecution-diagnostic}
\end{figure*}

\subsection{High-Level Policies}
\label{sec:high-level-policy-modeling}
\textbf{Operator Level.}
Following hardware-aware operator
models~\cite{zhang2024llmcompass,lee2025neusight}, the model treats each
GPU kernel of a call, fused or not, as a unit whose device time follows a
Roofline form~\cite{williams2009roofline}:
\begin{equation}
  t_o = \delta_o +
  \max\left(\frac{F_o}{\Pi},\frac{B_o}{W}\right),
  \label{eq:model-operator}
\end{equation}
where $F_o$ and $B_o$ are operation count and memory traffic, $\Pi$ and
$W$ are effective compute throughput and memory bandwidth in the current
hardware state, and $\delta_o$ is fixed per-unit overhead.
These terms distinguish compute, memory, and fixed-overhead limits.

\textbf{Inference Level.}
A call combines operator-level units, host work, and transfers in a
directed acyclic graph encoding dependencies and execution order.
With node duration $t_v$ and predecessor set $\operatorname{pred}(v)$,
\begin{equation}
  c_v = t_v + \max_{u\in\operatorname{pred}(v)} c_u,
  \qquad
  L = c_{\mathrm{sink}},
  \label{eq:model-inference}
\end{equation}
where the request latency $L$ is the critical path from dispatch to
result availability. Sequential denoising repeats a subgraph, so grouping
critical-path costs gives $L=L_0+n\,L_{\mathrm{step}}$ for $n$ steps with
mean step cost $L_{\mathrm{step}}$.
Runtime optimizations change the graph, and request gaps change node
costs through hardware power states.

\textbf{Task Level.}
Request latency contributes to task time through the wait exposed between
action chunks. Call $i$ is dispatched at $d_i$ and completes at
$a_i=d_i+L_i$. If the previous chunk finishes at $e_{i-1}$ and the new
chunk takes $\tau_i$ to execute, then
\begin{equation}
  W_i=\max(0,\,a_i-e_{i-1}),
  \qquad
  e_i=e_{i-1}+W_i+\tau_i,
  \label{eq:model-task}
\end{equation}
with $e_0=0$. Over $N$ calls, task time is
$T=e_N=\sum_i(W_i+\tau_i)$, with observation processing outside calls
added separately. Each call generates $H$ actions, affecting its
inference cost, while executing $K$ actions per call gives
$N=\lceil A/K\rceil$ for a rollout of $A$ actions.
Synchronous execution gives $W_i=L_i$. Earlier dispatch can reduce
$W_i$ by overlapping inference with action execution, but earlier
observations may also change action demand. We therefore take $A$ and
task outcomes from measured rollouts. With action execution unchanged,
eliminating exposed waits bounds task speedup by $1/(1-\phi)$, where
$\phi=\sum_i W_i/T$.

\textbf{Energy.}
The same execution timeline determines how long the hardware spends in
each activity state, linking task latency to energy consumption.
For hardware scope $\mathcal{B}$ (GPU, board, or module), partition this
timeline into disjoint intervals of duration $\Delta t_k$ and activity
state $s_k$, with average power $P_{\mathcal{B}}(s_k)$:
\begin{equation}
  E_{\mathcal{B}} =
    \sum_k P_{\mathcal{B}}(s_k)\,\Delta t_k .
  \label{eq:model-energy}
\end{equation}
In synchronous execution,
$E_{\mathcal{B}}=P_{\mathcal{B}}^{\mathrm{idle}}\sum_i\tau_i+\sum_i
E_{\mathcal{B},i}$ separates loaded-idle energy during action execution
from call energy $E_{\mathcal{B},i}$. With action duration and
loaded-idle power fixed, inference optimization affects only call energy.
Savings depend on the hardware scope, since longer execution
can offset lower power.

\subsection{Low-Level Control}
\label{sec:low-level-policy-modeling}
Periodic control reuses the operator and inference model for update
service time $S_i$, spanning input preparation through output
availability. With $J_i$ the delay from scheduled release to dispatch,
response time is
\begin{equation}
  R_i=J_i+S_i.
  \label{eq:model-control}
\end{equation}
Shared execution can increase both $J_i$ and the GPU waiting within
$S_i$, which Section~\ref{sec:co-execution} decomposes.
\par

\section[Reducing Co-execution Interference]{Reducing Co-execution Interference}
\label{sec:co-execution}

\begin{figure*}[!t]
  \centering
  \includegraphics[width=\textwidth]{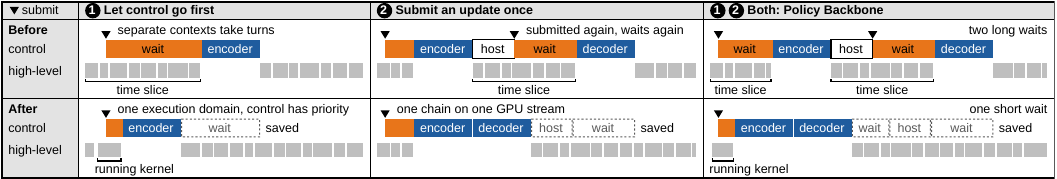}
  \caption{Policy Backbone's optimizations, before (top) and after
  (bottom). Control priority in one execution domain shortens the wait
  for the GPU (1), and single submission removes the encoder-decoder host
  round trip (2). Timelines are schematic.}
  \label{fig:backbone-optimization}
\end{figure*}

The measurements in Section~\ref{sec:shared-platform-characterization}
(F7) show that sharing a GPU with high-level inference can delay periodic
control. We observe that control work can wait for GPU service after
submission (Fig.~\ref{fig:coexecution-diagnostic}a), while intermediate
host synchronization can delay the submission of subsequent stages
(Fig.~\ref{fig:coexecution-diagnostic}b). These observations motivate
\emph{Policy Backbone}, which combines control-prioritized scheduling
with continuous update submission to reduce both sources of delay
while preserving the policies' computation
(Fig.~\ref{fig:backbone-optimization}).

\subsection{The Challenges of Sharing One GPU}
\label{sec:co-execution-root-cause}
\textbf{GPU Waiting Extends Control Response.}
A control update can wait for the GPU more than once.
Figure~\ref{fig:coexecution-diagnostic}a shows a control kernel starting
2.64\,ms after its launch API returns, while the controller shares the
GPU with GR00T. Figure~\ref{fig:coexecution-diagnostic}b shows the wait
recurring within one update: the SONIC decoder is submitted only
after the host synchronizes with the encoder, then starts 2.28\,ms after
its launch API returns. To locate these waits, we separate an
update's own execution from the waits along its progress and decompose
its service time $S_i$ (Section~\ref{sec:low-level-policy-modeling}) as
\begin{equation}
  S_i = C_i + \sum_{k=1}^{n_i} w_{i,k},
  \label{eq:coexecution-wait}
\end{equation}
where $C_i$ covers the update's own host and device execution and data
transfers, and $w_{i,k}$ is the duration of its $k$th waiting interval.
The following challenges examine how GPU scheduling prolongs these
waits and how host synchronization adds more of them.

\textbf{Challenge 1: Default GPU Scheduling Does Not Prioritize
Control.}
Separate processes submit the policies' GPU work through different
contexts, which the GPU normally serves in time slices~\cite{nvidiaMps}.
This schedule ignores the different response-time requirements of
high-rate feedback control and low-rate inference. A control update
can thus remain pending while the GPU serves the high-level context,
adding scheduling delay to its response time. Because a high-level call
occupies the GPU for tens to hundreds of milliseconds
(Table~\ref{tab:coexecution-results}a), an update released at any point
during the call can wait for its time slice.

\textbf{Challenge 2: An Update Gives Up the GPU Midway.}
Host synchronization can split a control update into separate GPU
submissions. In the original full SONIC path, the encoder's output
returns to the host before the decoder is invoked. The decoder thus
awaits host processing and submission after its input is
available on the GPU. High-level work can take the GPU in this
interval, so the decoder waits again
(Fig.~\ref{fig:coexecution-diagnostic}b). Each synchronization point
inside an update thus adds another wait behind high-level work.

\begin{figure*}[!t]
  \centering
  \includegraphics[width=\textwidth]{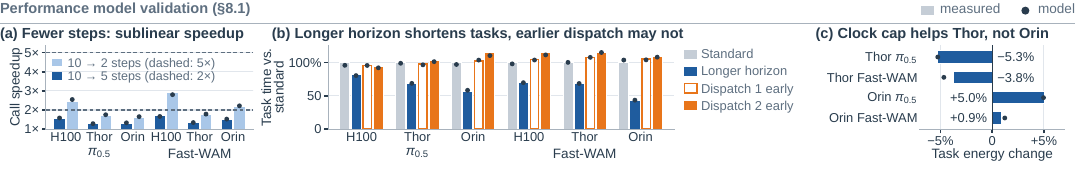}
  \caption{Performance model validation (values in
  Table~\ref{tab:model-validation}). (a)~Fewer denoising steps speed up
  calls sublinearly. (b)~A longer executed horizon shortens tasks, earlier
  dispatch may not. (c)~A GPU clock cap lowers task energy on Thor but not
  on Orin.}
  \label{fig:model-validation-findings}
\end{figure*}

\subsection[The Policy Backbone Runtime]{The Policy Backbone Runtime}
\label{sec:co-execution-runtime}
\label{sec:co-execution-requirements}
Policy Backbone turns each control update into a compiled execution
plan and runs it with two optimizations, one per challenge
(Fig.~\ref{fig:backbone-optimization}). Backend adapters describe each
control update's GPU stages and the data passed between them, and a
common compiler organizes these stages into the plan, making both
optimizations reusable across backends.

\textbf{Optimization 1: Let Control Go First.}
Policy Backbone uses a common execution domain, such as NVIDIA's
Multi-Process Service (MPS), so work from both policies can be scheduled
together~\cite{nvidiaMps}. The policies retain separate execution
streams. Assigning control a higher-priority stream allows its pending
kernels to be favored as GPU resources become available, reducing
scheduling delays for periodic updates~\cite{nvidiaCuda128ProgrammingGuide}.
The policies' kernels are unchanged, and only the order in which the
GPU serves ready kernels changes.

\textbf{Optimization 2: Submit an Update Once.}
Policy Backbone first binds each stage to its GPU input and output
buffers and compiles the update into a reusable execution plan. Each
update then invokes the native executor once to enqueue input transfers,
stage launches, and the output transfer consecutively on one stream.
Intermediate results remain in GPU buffers, allowing later stages
to be submitted without waiting for earlier stages to finish, while
stream ordering preserves their execution order. For full SONIC, the
executor queues both encoder and decoder graphs in this single invocation
and waits on a final completion event before returning.

\textbf{Combining Scheduling and Submission.}
The two optimizations are complementary, because advancing to the next
control stage requires both submitting its work and obtaining GPU
service. Continuous submission removes intermediate host synchronization
and queues later stages in advance. Control priority then favors these
stages over pending high-level work once their inputs are ready.
Fig.~\ref{fig:backbone-optimization} illustrates each step for one
update. With separate contexts, the update first waits for its time slice
and then waits again after the host round trip between encoder and
decoder. Control priority shortens the wait for the GPU (1), single
submission removes the host round trip (2), and together they reduce both
the host handoff delay and the GPU scheduling wait between control
stages.

\textbf{Reuse Across Backends.}
Policy Backbone reduces integration effort by separating backend-specific
execution from shared scheduling and submission logic. An adapter
expresses its backend's GPU work through a common description of buffers,
stages, and the data each stage reads and writes. The compiler uses this
description to validate the declared bindings, order the stages, and
place transfers, producing a plan for the shared executor. New
integrations only provide backend stages and buffer bindings and
reuse the scheduling, submission, and completion logic that all
backends share.

\begin{table*}[t]
  \centering
  \caption{Performance model validation against fewer denoising steps
  (a), longer executed horizons and earlier dispatch (b), and GPU clock caps
  (c), and the speedup and energy headroom in the replay measurements of
  Table~\ref{tab:main-results} (d).}
  \label{tab:model-validation}
  \footnotesize
  \setlength{\tabcolsep}{1.8pt}
  \renewcommand{\arraystretch}{0.95}
  \setlength{\aboverulesep}{0.25ex}
  \setlength{\belowrulesep}{0.4ex}
  \newcommand{\vlabel}[2]{\smash{\raisebox{-#1}[0pt][0pt]{\rotatebox[origin=c]{90}{#2}}}}
  \begin{minipage}[t]{0.475\textwidth}
    \centering
    \textbf{(a) Denoising steps: $L=L_0+n\,L_{\mathrm{step}}$}\\[1pt]
    \begin{tabular*}{\linewidth}{@{\extracolsep{\fill}}c@{\hspace{3pt}}lrrrrrrrrrr@{}}
      \toprule
      & & & $L_0$ & $L_{\mathrm{step}}$ & \multicolumn{3}{c}{\textbf{Call (ms)}} & \multicolumn{3}{c}{\textbf{Task (s)}} &  \\
      & & $n$ & (ms) & (ms) & \textbf{Model} & \textbf{Meas.} & \textbf{Diff.} & \textbf{Model} & \textbf{Meas.} & \textbf{Diff.} & \textbf{Succ.} \\
      \midrule
      \vlabel{31.9pt}{$\pi_{0.5}$} & H100 & 10 & 35.4 & 10.42 & 139.6 & 149.0 & $-6.3\%$ & 8.208 & 8.476 & $-3.16\%$ & 48/50 \\
       &  & 5 & 35.2 & 10.58 & 88.1 & 96.0 & $-8.3\%$ & 7.169 & 7.408 & $-3.24\%$ & 49/50 \\
       &  & 2 & 34.2 & 10.32 & 54.8 & 61.1 & $-10.2\%$ & 6.482 & 6.683 & $-3.01\%$ & 49/50 \\
      \addlinespace[1.5pt]
       & Thor & 10 & 153.7 & 22.13 & 375.0 & 376.0 & $-0.3\%$ & 13.443 & 13.471 & $-0.21\%$ & 48/50 \\
       &  & 5 & 157.4 & 26.73 & 291.1 & 290.9 & $0.0\%$ & 11.381 & 11.389 & $-0.07\%$ & 48/50 \\
       &  & 2 & 156.0 & 28.94 & 213.9 & 216.7 & $-1.3\%$ & 9.821 & 9.889 & $-0.69\%$ & 50/50 \\
      \addlinespace[1.5pt]
       & Orin & 10 & 668.1 & 71.94 & 1387.5 & 1562.4 & $-11.2\%$ & 36.460 & 40.592 & $-10.18\%$ & 50/50 \\
       &  & 5 & 668.2 & 74.85 & 1042.5 & 1186.1 & $-12.1\%$ & 27.920 & 31.057 & $-10.10\%$ & 49/50 \\
       &  & 2 & 667.8 & 85.85 & 839.5 & 975.2 & $-13.9\%$ & 24.372 & 27.449 & $-11.21\%$ & 49/50 \\
      \midrule
      \vlabel{31.9pt}{Fast-WAM} & H100 & 10 & 56.5 & 25.14 & 307.8 & 337.4 & $-8.8\%$ & 8.258 & 8.628 & $-4.29\%$ & 48/50 \\
       &  & 5 & 57.2 & 25.58 & 185.1 & 195.2 & $-5.2\%$ & 6.935 & 7.105 & $-2.40\%$ & 50/50 \\
       &  & 2 & 57.7 & 26.10 & 109.9 & 114.9 & $-4.3\%$ & 6.123 & 6.235 & $-1.80\%$ & 50/50 \\
      \addlinespace[1.5pt]
       & Thor & 10 & 192.5 & 35.33 & 545.8 & 543.6 & $+0.4\%$ & 10.596 & 10.578 & $+0.17\%$ & 49/50 \\
       &  & 5 & 196.2 & 41.98 & 406.1 & 403.2 & $+0.7\%$ & 9.387 & 9.360 & $+0.28\%$ & 49/50 \\
       &  & 2 & 202.0 & 51.81 & 305.7 & 303.7 & $+0.7\%$ & 8.203 & 8.187 & $+0.20\%$ & 49/50 \\
      \addlinespace[1.5pt]
       & Orin & 10 & 743.9 & 157.90 & 2322.9 & 2360.4 & $-1.6\%$ & 29.691 & 30.104 & $-1.37\%$ & 50/50 \\
       &  & 5 & 738.7 & 156.74 & 1522.4 & 1578.7 & $-3.6\%$ & 21.033 & 21.644 & $-2.82\%$ & 50/50 \\
       &  & 2 & 734.6 & 156.19 & 1047.0 & 1075.7 & $-2.7\%$ & 16.203 & 16.527 & $-1.96\%$ & 50/50 \\
      \bottomrule
    \end{tabular*}\par\vspace{4pt}
    \textbf{(c) Energy on Thor and Orin: $E=P_{\mathrm{inf}}T_{\mathrm{inf}}+P_{\mathrm{wait}}T_{\mathrm{wait}}$}\\[1pt]
    \begin{tabular*}{\linewidth}{@{\extracolsep{\fill}}c@{\hspace{3pt}}llrrrrrrrr@{}}
      \toprule
      & & \textbf{GPU} & $P_{\mathrm{inf}}$ & $P_{\mathrm{wait}}$ & $T_{\mathrm{inf}}$ & $T_{\mathrm{wait}}$ & \textbf{Model} & \textbf{Meas.} & & $E_{\mathrm{GPU}}$ \\
      & & \textbf{clock} & (W) & (W) & (s) & (s) & (J) & (J) & \textbf{Diff.} & (J) \\
      \midrule
      \vlabel{12.1pt}{$\pi_{0.5}$} & Thor & Default & 49.0 & 22.4 & 7.99 & 5.33 & 511.3 & 516.9 & $-1.1\%$ & 176.5 \\
       &  & Capped & 44.6 & 21.5 & 8.29 & 5.34 & 484.4 & 489.4 & $-1.0\%$ & 143.3 \\
      \addlinespace[1.5pt]
       & Orin & Default & 13.9 & 10.8 & 33.92 & 5.47 & 530.0 & 535.4 & $-1.0\%$ & - \\
       &  & Capped & 12.6 & 10.3 & 39.82 & 5.47 & 556.3 & 562.2 & $-1.1\%$ & - \\
      \midrule
      \vlabel{12.1pt}{Fast-WAM} & Thor & Default & 49.2 & 22.5 & 5.65 & 4.95 & 389.6 & 389.3 & $+0.1\%$ & 117.8 \\
       &  & Capped & 43.1 & 21.7 & 6.12 & 4.95 & 371.4 & 374.7 & $-0.9\%$ & 92.9 \\
      \addlinespace[1.5pt]
       & Orin & Default & 12.9 & 9.6 & 26.12 & 5.08 & 385.6 & 375.5 & $+2.7\%$ & - \\
       &  & Capped & 12.4 & 9.5 & 27.71 & 5.08 & 390.3 & 378.7 & $+3.0\%$ & - \\
      \bottomrule
    \end{tabular*}
  \end{minipage}\hfill
  \begin{minipage}[t]{0.507\textwidth}
    \centering
    \textbf{(b) Task level: $T=N\,\bar{W}+A\,\bar{\tau}$}\\[1pt]
    \begin{tabular*}{\linewidth}{@{\extracolsep{\fill}}c@{\hspace{3pt}}llrrrrrrr@{}}
      \toprule
      & & & & $\bar{W}$ & & \textbf{Model} & \textbf{Meas.} & &  \\
      & & \textbf{Execution} & $N$ & (ms) & $A$ & (s) & (s) & \textbf{Diff.} & \textbf{Succ.} \\
      \midrule
      \vlabel{43.3pt}{$\pi_{0.5}$} & H100 & Standard & 21.33 & 135.4 & 104.58 & 8.118 & 8.476 & $-4.2\%$ & 48/50 \\
       &  & Longer horizon & 10.96 & 144.0 & 104.63 & 6.810 & 6.903 & $-1.3\%$ & 49/50 \\
       &  & Dispatch 1 early & 23.52 & 100.8 & 114.58 & 8.100 & 8.125 & $-0.3\%$ & 50/50 \\
       &  & Dispatch 2 early & 27.15 & 44.6 & 131.80 & 7.801 & 8.019 & $-2.7\%$ & 46/50 \\
      \addlinespace[1.5pt]
       & Thor & Standard & 21.65 & 369.5 & 106.29 & 13.314 & 13.471 & $-1.2\%$ & 48/50 \\
       &  & Longer horizon & 10.83 & 374.8 & 103.87 & 9.253 & 9.319 & $-0.7\%$ & 47/50 \\
       &  & Dispatch 1 early & 23.29 & 314.5 & 113.47 & 12.999 & 13.150 & $-1.1\%$ & 49/50 \\
       &  & Dispatch 2 early & 27.13 & 260.1 & 131.67 & 13.641 & 13.819 & $-1.3\%$ & 45/50 \\
      \addlinespace[1.5pt]
       & Orin & Standard & 22.40 & 1515.4 & 109.00 & 39.394 & 40.592 & $-3.0\%$ & 50/50 \\
       &  & Longer horizon & 11.60 & 1563.4 & 111.10 & 23.690 & 23.259 & $+1.9\%$ & 50/50 \\
       &  & Dispatch 1 early & 24.35 & 1483.0 & 118.80 & 42.050 & 41.534 & $+1.2\%$ & 49/50 \\
       &  & Dispatch 2 early & 27.40 & 1391.2 & 133.63 & 44.800 & 46.669 & $-4.0\%$ & 43/50 \\
      \midrule
      \vlabel{43.3pt}{Fast-WAM} & H100 & Standard & 10.54 & 326.2 & 100.25 & 8.451 & 8.628 & $-2.1\%$ & 48/50 \\
       &  & Longer horizon & 3.53 & 321.5 & 97.64 & 6.017 & 6.081 & $-1.1\%$ & 45/50 \\
       &  & Dispatch 1 early & 12.02 & 265.7 & 115.11 & 8.949 & 9.046 & $-1.1\%$ & 46/50 \\
       &  & Dispatch 2 early & 14.03 & 209.8 & 133.32 & 9.610 & 9.997 & $-3.9\%$ & 40/50 \\
      \addlinespace[1.5pt]
       & Thor & Standard & 10.35 & 546.4 & 98.84 & 10.597 & 10.578 & $+0.2\%$ & 49/50 \\
       &  & Longer horizon & 3.72 & 564.5 & 102.96 & 7.248 & 7.234 & $+0.2\%$ & 47/50 \\
       &  & Dispatch 1 early & 11.70 & 497.5 & 111.47 & 11.394 & 11.365 & $+0.3\%$ & 47/50 \\
       &  & Dispatch 2 early & 13.22 & 443.8 & 125.95 & 12.164 & 12.164 & $0.0\%$ & 40/50 \\
      \addlinespace[1.5pt]
       & Orin & Standard & 10.60 & 2465.6 & 101.40 & 31.205 & 30.104 & $+3.7\%$ & 50/50 \\
       &  & Longer horizon & 3.47 & 2346.4 & 99.06 & 13.095 & 12.956 & $+1.1\%$ & 47/50 \\
       &  & Dispatch 1 early & 11.33 & 2288.8 & 107.39 & 31.302 & 31.627 & $-1.0\%$ & 46/50 \\
       &  & Dispatch 2 early & 12.12 & 2207.3 & 115.29 & 32.517 & 33.072 & $-1.7\%$ & 41/50 \\
      \bottomrule
    \end{tabular*}\par\vspace{4pt}
    \textbf{(d) Headroom on H100: speedup bounds ($\times$) and energy share}\\[1pt]
    \begin{tabular*}{\linewidth}{@{\extracolsep{\fill}}lrrrrrrrr@{}}
      \toprule
      & \multicolumn{4}{c}{\textbf{LIBERO-Spatial}} &
      \multicolumn{4}{c}{\textbf{RoboTwin}} \\
      \cmidrule(lr){2-5}\cmidrule(l){6-9}
      & Wait & \multicolumn{2}{c}{Kernels} & Energy & Wait &
      \multicolumn{2}{c}{Kernels} & Energy \\
      \textbf{Policy} & task & call & task & (\%) & task & call & task & (\%) \\
      \midrule
      $\pi_{0.5}$ & 1.66 & 1.38 & 1.12 & 54 & 1.02 & 1.30 & 1.01 & 7 \\
      DM0.5 & 2.38 & 1.15 & 1.08 & 65 & 1.06 & 1.19 & 1.01 & 14 \\
      Fast-WAM & 1.80 & 1.29 & 1.11 & 54 & 1.05 & 1.26 & 1.01 & 13 \\
      TurboVLA & 1.04 & 1.19 & 1.01 & 14 & 1.10 & 1.23 & 1.02 & 19 \\
      \bottomrule
    \end{tabular*}
  \end{minipage}
  \par\vspace{2pt}
  \begin{minipage}{\textwidth}
    \footnotesize
    Edge platforms use default DVFS. Task time runs from the first
    dispatch to the last executed action. (a, b) H100 rows use the
    successful episodes of 50 trials per setting on a Runpod-hosted GPU.
    Table~\ref{tab:main-results}a instead replays the successful episodes
    of 100 trials on a Modal-hosted GPU, so the absolute H100 values of the
    two tables differ. (b) The inputs of the model. $N$: recorded calls. $A$:
    recorded executed actions. $\bar{W}$: modeled exposed wait per call,
    from independently calibrated request latency. $\bar{\tau}$: 50\,ms per
    action.
    Longer horizon: 10 instead of 5 actions per call for $\pi_{0.5}$ and 32
    instead of 10 for Fast-WAM. Dispatch $q$ early: the next call starts $q$
    actions before the chunk ends. (c) Capped: GPU clock at 999 instead of
    1386\,MHz on Thor and 408 instead of 612\,MHz on Orin. Energy covers the
    Thor board and the Orin module, and $E_{\mathrm{GPU}}$ is the Thor GPU rail.
    (d) Speedup bounds from removing exposed waits (Wait) or kernel time
    (Kernels), and the share of GPU energy above loaded-idle power
    (Table~\ref{tab:standalone-measurements}a) while the robot acts.
  \end{minipage}
\end{table*}

\section{Evaluation}
\label{sec:evaluation}

\subsection{Performance Model Validation}
\label{sec:performance-model-validation}
We evaluate whether the model accurately captures how optimizations at
different execution levels propagate to task latency and energy.
We study $\pi_{0.5}$ and Fast-WAM on
LIBERO-Spatial across H100, Thor, and Orin, examining fewer denoising
steps, longer executed horizons, asynchronous inference, and, on the
edge platforms, GPU clock caps (Table~\ref{tab:model-validation}). We
first check the operator-level form against clock scaling.

\textbf{Operator Level.}
Summed over a call's kernels, the Roofline form of
Eq.~\ref{eq:model-operator} gives a fixed overhead plus terms that scale
with the inverse GPU and memory clocks. Calibrated on three settings of
Thor's clock sweep (Table~\ref{tab:standalone-measurements}d), it predicts
request latency at the two remaining settings within 3.7\% for DM0.5 and
9.0\% for Fast-WAM.

\textbf{Fewer Denoising Steps.}
We vary the number of denoising steps to test how inference speedups
translate into task-time savings. For each $n$, we independently profile $L_0$ and
$L_{\mathrm{step}}$ on the tasks' initial observations and estimate request
latency as $L=L_0+n\,L_{\mathrm{step}}$. Propagating these estimates
through the recorded calls and actions gives task-time errors up to
4.29\% on H100, 0.69\% on Thor, and 11.21\% on Orin
(Table~\ref{tab:model-validation}a). The model thus connects the
sublinear call acceleration (Fig.~\ref{fig:model-validation-findings}a)
to its task-time savings.

\textbf{Longer Executed Horizon.}
We increase the number of actions executed per call to test how fewer
inference calls affect task time. With independently calibrated request
latency and recorded call and action counts, modeled task time agrees
with measurements within 1.9\% (Table~\ref{tab:model-validation}b).
The model thus connects the executed horizon to task latency through
changes in inference waits and action demand
(Fig.~\ref{fig:model-validation-findings}b).

\textbf{Asynchronous Inference.}
Earlier dispatch can overlap inference with action execution, while
changes in observation timing may alter the number of calls and actions
needed to complete a task (Fig.~\ref{fig:model-validation-findings}b).
For asynchronous inference, the maximum task-time error is
approximately 4.0\% (Table~\ref{tab:model-validation}b). The model thus connects
inference scheduling to task latency by accounting for both overlap and
changes in call and action counts.

\textbf{GPU Clock Cap.}
Capping the GPU clock lowers inference power but prolongs execution,
including energy consumption outside the GPU. We combine separately
calibrated power with modeled inference and waiting durations to estimate
task energy over the declared hardware scope. Estimates agree with Thor
board and Orin module measurements within 3.1\%
(Table~\ref{tab:model-validation}c). Accounting for both power and duration
explains why clock capping saves board energy on Thor but increases module
energy on Orin (Fig.~\ref{fig:model-validation-findings}c).

\textbf{Headroom.}
Using the traced kernel-time share, we estimate the maximum benefit of
accelerating GPU kernel execution while holding other costs and the action
schedule fixed. Eliminating kernel execution time yields estimated call
speedups of $1.15$-$1.38\times$, which translate into task speedups of only
$1.01$-$1.12\times$ on H100 (Table~\ref{tab:model-validation}d).
Remaining call costs and physical action execution therefore constrain
the task-level benefit of faster kernels. We also bound gains from
eliminating exposed inference waits and GPU-energy savings with action
duration and loaded-idle power fixed. These bounds quantify how much
task-level improvement each optimization target can offer.

\subsection{Co-execution Optimization}
\label{sec:co-execution-optimization}
We evaluate Policy Backbone on H100, Thor, and Orin by replaying
recorded observations, against uncoordinated co-execution with one
process per policy (Original in Table~\ref{tab:coexecution-results}). Both
use the same backends, PyTorch for high-level policies and ONNX Runtime
for controllers, so the comparison isolates coordination from kernel
performance. Policy computation and request rates are unchanged, outputs
are checked against the original backends, and we report response time
and request completion for both policies. Policy Backbone targets
controllers that run on the GPU.

\begin{table*}[t]
  \centering
  \caption{Policy Backbone compared with uncoordinated co-execution
  (Original) and SM partitioning (Green contexts): (a)~response time across
  pairs and platforms, (b)~ablation of the two optimizations, and
  (c)~SONIC landing success under control timing measured on Thor. Response
  times are P50 / P99 in ms.}
  \label{tab:coexecution-results}
  \footnotesize
  \setlength{\tabcolsep}{1.8pt}
  \renewcommand{\arraystretch}{0.95}
  \setlength{\aboverulesep}{0.25ex}
  \setlength{\belowrulesep}{0.4ex}
  \textbf{(a) Response time across pairs and platforms}\\[1pt]
  \begin{tabular*}{\textwidth}{@{}l@{\hspace{5pt}}l@{\extracolsep{\fill}}rrrrrr@{}}
    \toprule
    & & \multicolumn{3}{c}{\textbf{Control response}} &
    \multicolumn{3}{c}{\textbf{High-level response}} \\
    \cmidrule(lr){3-5}\cmidrule(l){6-8}
    & \textbf{High-level + control policy} &
    Original & Green contexts & Backbone &
    Original & Green contexts & Backbone \\
    \midrule
    H100 & GR00T N1.6 (3\,Hz) + HOMIE & 0.980 / 1.812 & 0.983 / 1.785 & 0.714 / 1.252 & 89.5 / 92.4 & 80.5 / 101.6 & 88.4 / 94.3 \\
     & OpenHLM (1.2\,Hz) + full SONIC & 1.714 / 5.392 & 1.771 / 2.959 & 1.150 / 1.812 & 140.8 / 171.0 & 154.1 / 199.4 & 136.7 / 161.0 \\
     & $\Psi_0$ (2\,Hz) + SONIC decoder & 1.235 / 2.251 & 1.049 / 1.776 & 0.782 / 1.355 & 223.6 / 248.1 & 229.4 / 273.9 & 216.8 / 234.6 \\
    \midrule
    Thor & GR00T N1.6 (3\,Hz) + HOMIE & 0.972 / 5.247 & 0.944 / 1.745 & 0.613 / 1.043 & 137.4 / 146.2 & 172.1 / 182.6 & 133.1 / 140.4 \\
     & OpenHLM (1.2\,Hz) + full SONIC & 2.791 / 21.949 & 5.995 / 14.436 & 1.820 / 4.371 & 380.8 / 399.9 & 408.8 / 426.4 & 317.0 / 349.1 \\
     & $\Psi_0$ (2\,Hz) + SONIC decoder & 1.311 / 7.022 & 1.561 / 4.326 & 0.523 / 1.202 & 483.7 / 521.3 & 710.6 / 1048.0 & 480.4 / 504.5 \\
    \midrule
    Orin & GR00T N1.6 (3\,Hz) + HOMIE & 2.023 / 4.067 & 1.086 / 2.435 & 0.462 / 1.460 & 578.6 / 739.2 & 595.2 / 755.5 & 558.5 / 719.4 \\
     & OpenHLM (1.2\,Hz) + full SONIC & 8.060 / 10.031 & 12.700 / 19.145 & 4.581 / 6.868 & 1982.1 / 2389.2 & 3858.2 / 4278.1 & 1898.6 / 2277.9 \\
     & $\Psi_0$ (2\,Hz) + SONIC decoder & 1.488 / 3.908 & 2.711 / 3.815 & 0.996 / 1.965 & 1450.7 / 1686.4 & 2219.8 / 2559.4 & 1410.4 / 1668.0 \\
    \bottomrule
  \end{tabular*}
  \par\vspace{4pt}
  \begin{tabular}[t]{@{}c@{}}
    \textbf{(b) Ablation: GR00T N1.6 + HOMIE}\\[1pt]
    \begin{tabular}{@{}lrr@{\hspace{7pt}}rr@{\hspace{7pt}}rr@{}}
      \toprule
      & \multicolumn{2}{c}{\textbf{H100}} & \multicolumn{2}{c}{\textbf{Thor}} &
      \multicolumn{2}{c}{\textbf{Orin}} \\
      \cmidrule(lr){2-3}\cmidrule(lr){4-5}\cmidrule(l){6-7}
      \textbf{Configuration} & Control & High-level & Control & High-level &
      Control & High-level \\
      \midrule
      Original & 0.980 / 1.812 & 89.5 / 92.4 & 0.972 / 5.247 & 137.4 / 146.2 & 2.023 / 4.067 & 578.6 / 739.2 \\
      Control first & 0.897 / 1.464 & 88.3 / 90.2 & 0.869 / 2.147 & 134.0 / 141.5 & 0.923 / 3.155 & 575.3 / 740.2 \\
      Single submission & 0.734 / 1.324 & 90.2 / 93.2 & 0.626 / 4.767 & 139.0 / 147.0 & 0.735 / 2.694 & 558.2 / 721.5 \\
      Both & 0.714 / 1.252 & 88.4 / 94.3 & 0.613 / 1.043 & 133.1 / 140.4 & 0.462 / 1.460 & 558.5 / 719.4 \\
      \bottomrule
    \end{tabular}
  \end{tabular}\hfill
  \begin{minipage}[t]{0.40\textwidth}
    \centering
    \textbf{(c) SONIC landing}\\[1pt]
    \begin{tabular*}{\linewidth}{@{}l@{\extracolsep{\fill}}rrr@{}}
      \toprule
      & \textbf{Alone} & \textbf{Shared} & \textbf{Backbone} \\
      \midrule
      Response (ms) & 5.009 / 6.693 & 2.791 / 21.949 & 1.820 / 4.371 \\
      Landing success & 44/50 & 28/50 & 47/50 \\
      \bottomrule
    \end{tabular*}\par\vspace{2pt}
    \raggedright
    (c) Thor, default DVFS. Landing perturbation: 300\,N.
    Shared/Backbone run with OpenHLM at 1.2\,Hz.
    Control releases at 50\,Hz.
  \end{minipage}
  \par\vspace{2pt}
  \begin{minipage}{\textwidth}
    \footnotesize
    Edge platforms use default DVFS. Response times cover completed
    requests. (a) Table~\ref{tab:coexecution-completions} reports request counts.
    Green contexts give the controller 16 of 132 SMs on H100,
    2 of 20 on Thor, and 2 of 16 on Orin.
    (b) Control first: both policies under MPS, with a high-priority
    control stream. Single submission: each update is submitted once, with
    intermediates kept on the GPU.
  \end{minipage}
\end{table*}

\begin{figure*}[!t]
  \centering
  \includegraphics[width=\textwidth]{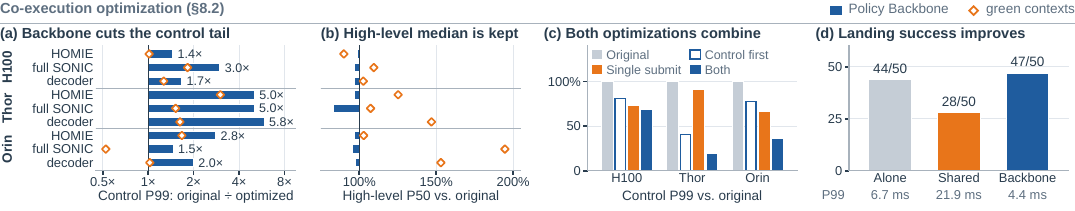}
  \caption{Policy Backbone results (values in Table~\ref{tab:coexecution-results}).
  (a)~Control P99 falls $1.4\times$-$5.8\times$ versus uncoordinated
  co-execution. (b)~High-level medians stay near the original. (c)~The two optimizations combine.
  (d)~SONIC landing success under a 300\,N perturbation with Thor timing
  is 44/50 alone, 28/50 shared with OpenHLM, and 47/50 with Policy Backbone.}
  \label{fig:backbone-findings}
\end{figure*}

\textbf{Tail Response Time Across Pairs and Platforms.}
Policy Backbone lowers control P99 for every tested pair, by
$5.0\times$-$5.8\times$ on Thor, $1.4\times$-$3.0\times$ on H100, and
$1.5\times$-$2.8\times$ on Orin (Fig.~\ref{fig:backbone-findings}a,
Table~\ref{tab:coexecution-results}a). High-level execution generally
benefits as well: its median response time improves on both edge
platforms and changes little on H100. Policy Backbone also completes at
least as many requests of both policies as the uncoordinated baseline on
every platform (Table~\ref{tab:coexecution-completions}).

\textbf{Comparison with SM Partitioning.}
Reserving dedicated SMs for periodic control offers a direct way to reduce
competition with high-level inference for compute resources, making SM
partitioning a natural co-execution baseline.
We implement this approach using CUDA green contexts~\cite{nvidiaGreenContexts},
placing both policies in one process and reserving SMs for the controller.
In the tested configurations, Policy Backbone achieves lower P99 response
time for both policies than the green-context baseline
(Table~\ref{tab:coexecution-results}a).

\textbf{Ablation Study.}
We evaluate control-first scheduling and single submission
individually and jointly to isolate their contributions
(Fig.~\ref{fig:backbone-findings}c, Table~\ref{tab:coexecution-results}b).
Each optimization alone reduces control P99, but combining them
achieves the lowest control median and P99 on every platform.
The two optimizations address complementary sources of delay: scheduling
prioritizes pending control work, while single submission removes
intermediate host synchronization that interrupts its progress.
Both are therefore needed to achieve Policy Backbone's full reduction in
control response time.

\textbf{Task Outcome.}
Policy Backbone raises SONIC's landing success from 28 to 47 of 50
in closed-loop simulations with Thor response traces, against 44 with
standalone control (Fig.~\ref{fig:backbone-findings}d,
Table~\ref{tab:coexecution-results}c). Standalone timing is not an upper
bound here because all three traces use default DVFS. Alone, SONIC's
short updates leave the GPU lightly loaded, so DVFS lowers the clock and
the standalone median response time (5.0\,ms) exceeds the shared one
(2.8\,ms, Section~\ref{sec:efficiency-evaluation-gap}).

\textbf{Request Completion.}
Table~\ref{tab:coexecution-completions} reports scheduled and completed
requests for each 100\,s window on Thor and Orin. Response-time percentiles
cover completed requests, with skipped releases counted separately
(Section~\ref{sec:benchmark-setup}). On H100, all scheduled requests complete in every
condition. In the ablation of Table~\ref{tab:coexecution-results}(b), H100
and Thor complete all requests. Across its four configurations (in table
order), Orin completes 4{,}995, 5{,}000, 4{,}995, and 5{,}000 of 5{,}000
control requests and 244, 245, 256, and 256 of 300 high-level requests.

\begin{table}[H]
  \centering
  \caption{Requests scheduled and completed in each 100\,s window of
  Table~\ref{tab:coexecution-results}(a) on Thor and Orin. On H100, all
  scheduled requests complete.}
  \label{tab:coexecution-completions}
  \footnotesize
  \setlength{\tabcolsep}{2.2pt}
  \renewcommand{\arraystretch}{0.95}
  \setlength{\aboverulesep}{0.25ex}
  \setlength{\belowrulesep}{0.4ex}
  \begin{tabular*}{\columnwidth}{@{}l@{\hspace{4pt}}l@{\extracolsep{\fill}}rrrr@{}}
    \toprule
    & & & \multicolumn{3}{c}{\textbf{Completed}} \\
    \cmidrule(l){4-6}
    & \textbf{High-level + control policy} & Scheduled & Original & Green & Backbone \\
    \midrule
    \multicolumn{6}{@{}l}{\emph{Control requests}} \\
    Thor & GR00T N1.6 + HOMIE & 5{,}000 & 5{,}000 & 5{,}000 & 5{,}000 \\
     & OpenHLM + full SONIC & 5{,}000 & 5{,}000 & 4{,}989 & 5{,}000 \\
     & $\Psi_0$ + SONIC decoder & 5{,}000 & 5{,}000 & 5{,}000 & 5{,}000 \\
    \addlinespace[1.5pt]
    Orin & GR00T N1.6 + HOMIE & 5{,}000 & 4{,}995 & 4{,}995 & 5{,}000 \\
     & OpenHLM + full SONIC & 5{,}000 & 4{,}994 & 4{,}993 & 5{,}000 \\
     & $\Psi_0$ + SONIC decoder & 5{,}000 & 4{,}995 & 4{,}995 & 5{,}000 \\
    \midrule
    \multicolumn{6}{@{}l}{\emph{High-level requests}} \\
    Thor & GR00T N1.6 + HOMIE & 300 & 300 & 300 & 300 \\
     & OpenHLM + full SONIC & 120 & 120 & 120 & 120 \\
     & $\Psi_0$ + SONIC decoder & 200 & 200 & 187 & 200 \\
    \addlinespace[1.5pt]
    Orin & GR00T N1.6 + HOMIE & 300 & 244 & 233 & 256 \\
     & OpenHLM + full SONIC & 120 & 64 & 29 & 68 \\
     & $\Psi_0$ + SONIC decoder & 200 & 86 & 54 & 87 \\
    \bottomrule
  \end{tabular*}
  \par\vspace{2pt}
  \begin{minipage}{\columnwidth}\raggedright
  Green: green contexts. A scheduled request that is not completed is
  skipped.
  \end{minipage}
\end{table}

\par

\section{Related Work}
\label{sec:related-work}

\textbf{Efficiency Benchmarking and Modeling.}
Efficiency benchmarks, characterizations, and performance models
cover inference, computing components, or single policies. MLPerf
Inference~\cite{reddi2019mlperfInference} and MLPerf
Power~\cite{tschand2024mlperfPower} set common rules for performance and
energy evaluation, RobotPerf~\cite{mayoral2023robotperf} benchmarks
robotics computing components, and architecture studies characterize and
accelerate classical robot
kernels~\cite{bakhshalipour2024tartan,shah2024collision,hao2024orianna,liu2026arborist,li2025rtgs,chen2025octocache} and the power of
LLM inference under frequency
scaling~\cite{patel2024llmpower,stojkovic2025dynamollm}. The Speedup
Paradox~\cite{wang2026speedupParadox} and From Inference Efficiency to
Embodied Efficiency~\cite{li2026embodiedEfficiency} examine how inference
choices affect task execution, and Beyond LLM
Serving~\cite{jung2026beyondLlmServing} characterizes VLA latency, energy,
and task performance on server and onboard platforms.
RoboClock~\cite{zhao2026roboClock} evaluates time-constrained manipulation
by advancing the simulation clock to account for inference and control
delays.
Paleo~\cite{qi2017paleo}, LLMCompass~\cite{zhang2024llmcompass},
Habitat~\cite{yu2021habitat}, and NeuSight~\cite{lee2025neusight} predict
per-call cost from computation and hardware, and
VLA-Perf~\cite{jiang2026vlaPerf} specializes such modeling to VLA
inference. For autonomous machines, cyber-physical performance models
relate onboard compute to mission-level performance~\cite{krishnan2022uavRoofline,krishnan2022autopilot},
and system-level analyses characterize generative AI in embodied
systems~\cite{wan2025genaiEmbodied}. EmbodiedPerf adds a common contract that spans task costs and
control responsiveness, including co-execution interference
(Table~\ref{tab:related-work-coverage}), and its model extends per-call
cost to the task through measured call counts, action durations, and
power states.

\textbf{Efficient Policy Execution.}
Execution optimizations change per-call cost, invocation
patterns, or observation timing. OpenVLA-OFT~\cite{kim2025openvlaOft}
combines parallel decoding with action chunking,
EfficientVLA~\cite{yang2025efficientVla} prunes and caches features,
VLA-Cache~\cite{xu2025vlaCache} reuses visual tokens, and real-time chunking~\cite{black2025rtc} and
SmolVLA~\cite{shukor2025smolvla} overlap inference with action execution.
Architecture co-designs also target embodied robots.
DaDu-Corki~\cite{huang2025corki} predicts trajectories to call the policy
less often, and CREATE~\cite{xie2026create} lowers the voltage of an
embodied planner and controller within their error tolerance.
ReCA~\cite{wan2025reca} and integrated task and motion planning
acceleration~\cite{wan2024thinkingMoving} target cooperative embodied
agents, and planner-hardware co-design exploits sparsity in world-model
planning~\cite{zhu2026differentialSparsity}.
EmbodiedPerf measures how such changes affect whole tasks.

\textbf{GPU Sharing.}
GPU-sharing systems isolate or prioritize concurrent DNN workloads.
Paella~\cite{ng2023paella} controls kernel scheduling in software,
Orion~\cite{strati2024orion} selects operators by their resource demands,
REEF~\cite{han2022reef} combines reset-based preemption with controlled
concurrent execution, and Tally~\cite{zhao2025tally} schedules at
thread-block level for performance isolation. Policy Backbone instead
targets periodic feedback control that shares a GPU with low-rate
inference, and its evaluation extends to task success.

\section{Conclusion}
\label{sec:conclusion}

We presented EmbodiedPerf, a benchmark suite and methodology for
comparable, interference-aware, and task-grounded efficiency evaluation
of embodied policies. Its measurements show that much of an embodied
task's time and energy lies outside accelerated computation, and that GPU
sharing inflates the control tail far more than its median. A performance
model built on these findings captures the effects of four optimizations
with task-latency and energy errors within 11.2\% and 3.1\%, and Policy
Backbone lowers control P99 response time by up to $5.8\times$. Embodied
platforms should be designed around task execution and timely control,
accounting for the interaction between computation and physical action.

\begin{acks}
We thank Vijay Janapa Reddi (Harvard), Jiayuan Mao (UPenn), Yaqi Xie
(UIUC), Pumiao Yan, Eric Zhao, and Anand Lalwani (Sparse Labs) for their
valuable discussions and suggestions.

\textbf{Generative AI usage.} The authors used generative AI tools (Claude
and ChatGPT) to assist with developing plotting scripts and editing the
text for grammar and clarity. All research ideas, design decisions,
experiments, and results are the authors' own, and the authors reviewed
and take responsibility for all content.
\end{acks}

\bibliographystyle{ACM-Reference-Format}
\bibliography{references}

\end{document}